\documentclass[]{fairmeta} %

\usepackage{amsmath,amsfonts,bm}

\def\eqref#1{equation~\ref{#1}}

\def\1{\bm{1}}

\DeclareMathAlphabet{\mathsfit}{\encodingdefault}{\sfdefault}{m}{sl}
\SetMathAlphabet{\mathsfit}{bold}{\encodingdefault}{\sfdefault}{bx}{n}

\usepackage{CJKutf8}
\usepackage[utf8]{inputenc}  %
\usepackage[T1]{fontenc}     %
\usepackage{hyperref}        %
\usepackage{url}             %
\usepackage{booktabs}        %
\usepackage{amsfonts}        %
\usepackage{nicefrac}        %
\usepackage{microtype}       %
\usepackage{graphicx}
\usepackage{multicol}
\usepackage{multirow}
\usepackage{xspace}
\usepackage{wrapfig}
\usepackage{enumitem}
\usepackage[dvipsnames,table]{xcolor}
\usepackage{colortbl}
\usepackage{caption}
\usepackage{algorithm}
\usepackage{algorithmic}
\usepackage{subcaption}
\usepackage{tikz}
\usetikzlibrary{arrows.meta,positioning,calc}
\usepackage{wrapfig}
\usepackage{xspace}

\usepackage{multicol}
\usepackage{multirow}
\usepackage{pifont}
\usepackage{tabularx}
\newcolumntype{R}{>{\raggedleft\arraybackslash}X}
\definecolor{lightblue}{RGB}{220,235,250}
\definecolor{lightgray}{gray}{0.91}

\definecolor{reallab-red}{RGB}{248,191,199}
\definecolor{reallab-blue}{RGB}{59,161,255}
\definecolor{reallab-green}{RGB}{157,207,127}
\definecolor{reallab-yellow}{RGB}{249,180,13}

\usepackage[most,skins,theorems]{tcolorbox}
\usepackage{listings}
\newtcolorbox{promptbox}[1][]{
  enhanced, breakable,
  colback=gray!1,      
  colframe=gray!60,    
  coltitle=black,      
  boxrule=2pt,
  arc=10pt,
  left=6pt, right=6pt, top=6pt, bottom=6pt,
  title={#1}, fonttitle=\bfseries,
  attach boxed title to top left={yshift*=-3mm},
  boxed title style={colback=gray!10}
}

\tcbset{
  aibox/.style={
    width=\linewidth,
    top=8pt,
    bottom=4pt,
    colback=reallab-red!15,
    colframe=reallab-red,
    colbacktitle=reallab-red!90!black,
    enhanced,
    center,
    attach boxed title to top left={yshift=-0.1in,xshift=0.15in},
    boxed title style={boxrule=0pt,colframe=white,},
  }
}
\newtcolorbox{AIbox}[2][]{aibox,title=#2,#1}

\usepackage{amsthm}
\theoremstyle{plain}

\theoremstyle{definition}

\theoremstyle{remark}

\title{
\raisebox{-0.08em}{\includegraphics[height=1em,trim=90bp 200bp 90bp 210bp,clip]{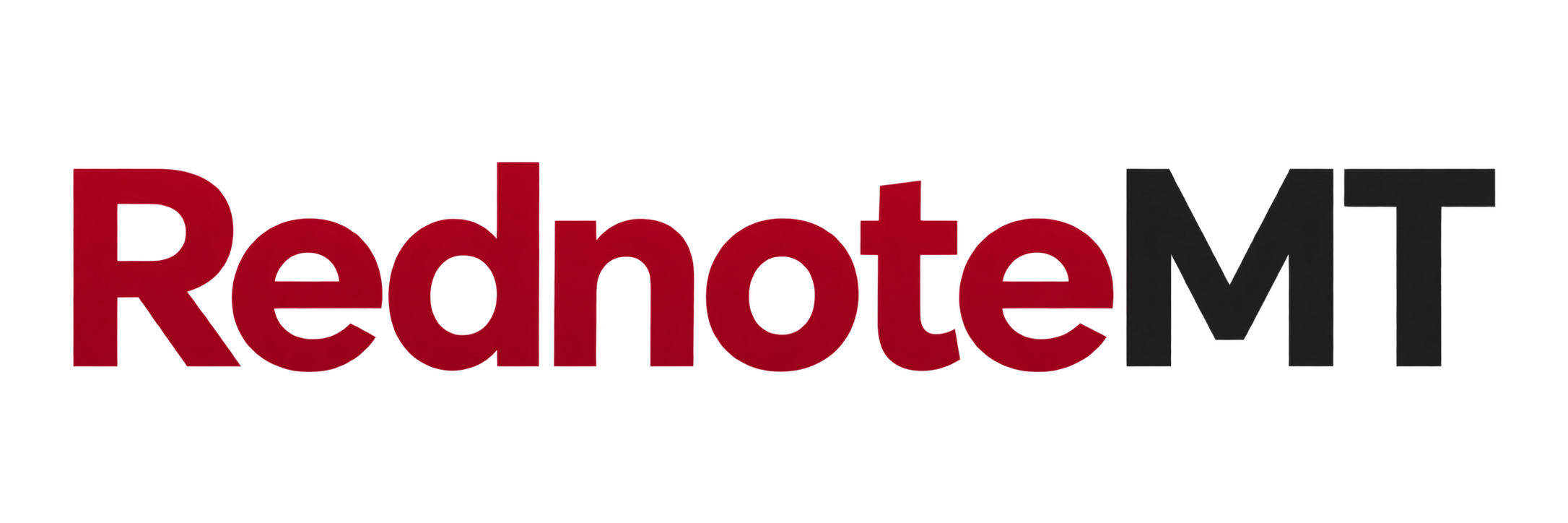}}\,: Technical Report
}

\author[1,*]{Linjuan Wu}
\author[1,2,*]{Yiwen Qiu}
\author[1,*]{Ye Guo}
\author[1]{Xinze Lyu}
\author[1,2]{Dingming Li}
\author[1]{Zhongyi Sang}
\author[1]{Hui Yao}
\author[1,2]{Xing Yue}
\author[1,\dagger]{Zhe Xu}
\author[1]{Fei Zhao}
\author[1]{Mu Chuan}
\author[1]{Yao Hu}
\author[1]{Xiaobo Wang}
\author[2]{Weiming Lu}
\author[2]{Jun Xiao}
\author[2,\ddagger]{Yongliang Shen}

\affiliation[1]{Xiaohongshu Inc}
\affiliation[2]{Zhejiang University}

\contribution[*]{Equal contribution}
\contribution[\dagger]{Project leader}
\contribution[\ddagger]{Corresponding author}
\contact{\email{wulinjuan@xiaohongshu.com}, \email{qiuyiwen@zju.edu.cn}, \email{syl@zju.edu.cn}}

\abstract{
  Social media translation requires preserving cultural meaning, emotional tone, and communicative intent under incomplete context and continually evolving language, making both translation and its evaluation challenging.
  We present RednoteMT, a model family and development framework that uses cultural effectiveness as a shared objective for evaluation, data construction, post-training, and inference.
  The framework combines Agent Judger, a domain-specific evaluator augmented with adaptive cultural knowledge retrieval, and Agent Translation, a pluggable workflow in which models decide whether to retrieve external evidence before producing a translation.
  Building on this framework, we train RednoteMT-pro from GLM-5 (744B-A40B) through supervised fine-tuning and group relative policy optimization, and RednoteMT from Qwen3.6-27B through agentic supervised fine-tuning on refined trajectories covering retrieval decisions, tool use, and evidence-informed translation.
  On CUE-MT, a human-evaluated set of 980 social media translation examples, RednoteMT-pro achieves state-of-the-art performance among the large models evaluated, with a culturally ineffective translation rate of 4.49\%, tied with Kimi-K3. 
  The 27B RednoteMT model achieves a 5.82\% culturally ineffective translation rate in non-thinking mode. Together, the two models target a balance between cultural effectiveness and inference efficiency through complementary model scales and training strategies.
}

\runningtitle{RednoteMT: Technical Report}

\begin{document}

\maketitle

\begin{figure}[h]
  \centering
  \resizebox{\linewidth}{!}{\begin{tikzpicture}[x=1cm,y=1cm,font=\sffamily\scriptsize]
  \definecolor{overviewblue}{RGB}{38,109,164}
  \definecolor{overviewcoral}{RGB}{190,65,80}
  \definecolor{overviewgray}{RGB}{166,181,194}
  \fill[blue!3,rounded corners=3pt] (0,0) rectangle (7.35,6.25);
  \fill[red!2,rounded corners=3pt] (7.6,0) rectangle (16.2,6.25);
  \node[anchor=west,font=\sffamily\bfseries\small] at (0.25,5.94) {Judging: Rednote-Judge};
  \node[anchor=west,text=gray!80!black] at (0.25,5.59) {1,400 human-labeled translations};
  \node[anchor=west,font=\bfseries] at (0.25,5.08) {Binary accuracy (\%) $\uparrow$};
  \node[anchor=west,font=\bfseries] at (0.25,2.70) {Four-class exact match (\%) $\uparrow$};
  \foreach \tick in {0,25,50,75,100} {
    \draw[gray!18] (2.55+0.037*\tick,3.17) -- (2.55+0.037*\tick,4.83);
    \draw[gray!18] (2.55+0.037*\tick,0.79) -- (2.55+0.037*\tick,2.44);
    \node[text=gray!75!black,font=\tiny] at (2.55+0.037*\tick,2.99) {\tick};
    \node[text=gray!75!black,font=\tiny] at (2.55+0.037*\tick,0.60) {\tick};
  }
  \foreach \name/\row/\val/\col in {
    Static Judger/4.53/68.36/overviewgray,
    Gemini/3.99/71.91/overviewgray,
    Agent Judger/3.45/77.29/overviewblue,
    Static Judger/2.15/41.00/overviewgray,
    Gemini/1.61/46.11/overviewgray,
    Agent Judger/1.07/51.86/overviewblue} {
    \node[anchor=east] at (2.40,\row) {\name};
    \fill[\col] (2.55,\row-0.14) rectangle (2.55+0.037*\val,\row+0.14);
    \node[anchor=west,font=\bfseries,text=\col!75!black] at (2.61+0.037*\val,\row) {\val};
  }
  \node[anchor=west,font=\sffamily\scriptsize\bfseries,text=overviewblue] at (0.25,0.22) {Agent gains: +8.93 accuracy / +10.86 EM (pp)};
  \node[anchor=west,font=\sffamily\bfseries\small] at (7.85,5.94) {Translation: CUE-MT (980)};
  \node[anchor=west,text=gray!80!black] at (7.85,5.59) {Bad-case rate (\%) $\downarrow$ \quad lower is better};
  \foreach \tick in {0,2,4,6,8} {
    \draw[gray!18] (11.30+0.45*\tick,0.95) -- (11.30+0.45*\tick,5.13);
    \node[text=gray!75!black,font=\tiny] at (11.30+0.45*\tick,0.74) {\tick};
  }
  \foreach \name/\row/\val/\col in {
    Kimi-K3/4.84/4.49/overviewgray,
    Gemini (no workflow)/4.32/4.90/overviewgray,
    GLM-5.2/3.80/6.84/overviewgray,
    Claude Opus 5/3.28/8.06/overviewgray,
    GPT5.6 Terr/2.76/8.37/overviewgray,
    RednoteMT-pro (no workflow)/2.24/6.63/overviewgray,
    RednoteMT-pro/1.72/4.49/overviewcoral,
    RednoteMT (27B)/1.20/5.82/overviewcoral} {
    \node[anchor=east] at (11.15,\row) {\name};
    \fill[\col] (11.30,\row-0.13) rectangle (11.30+0.45*\val,\row+0.13);
    \node[anchor=west,font=\bfseries,text=\col!75!black] at (11.36+0.45*\val,\row) {\val};
  }
  \node[anchor=west,font=\sffamily\scriptsize\bfseries,text=overviewcoral] at (7.85,0.22) {RednoteMT-pro with workflow: 6.63\% $\rightarrow$ 4.49\%};
\end{tikzpicture}}
  \caption{Overview of the results. Left: agreement with human labels on Rednote-Judge (1,400 human-labeled examples); Static Judger is the single-source SFT--GRPO checkpoint used by Agent Judger. Right: translation bad-case rates on CUE-MT (980 human-labeled examples). The workflow reduces RednoteMT-pro's rate by 2.14 percentage points.}
  \label{fig:performance-overview}
\end{figure}
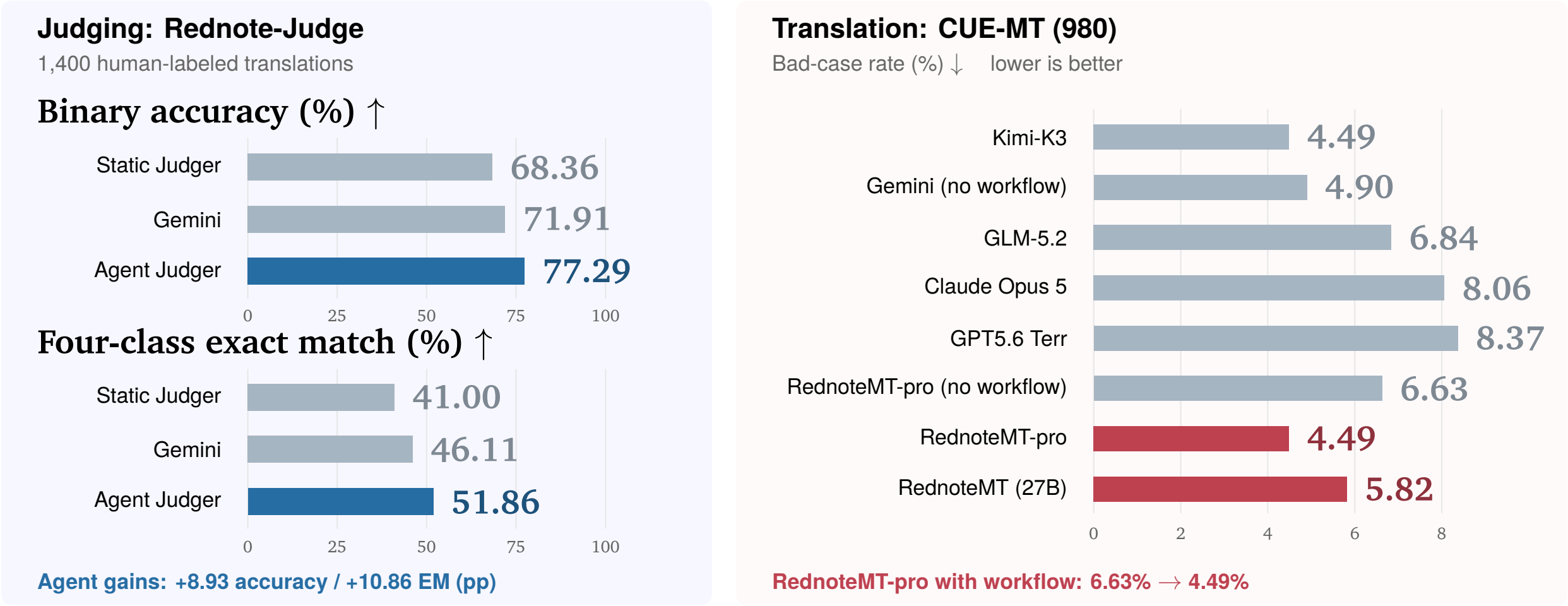

\clearpage
\tableofcontents
\clearpage

\section{Introduction}
\label{sec:intro}

Social media translation must preserve meaning in language that is informal, culturally specific, and continually changing. Posts and comments contain slang, wordplay, emotional cues, and community-specific references whose interpretation may depend on the surrounding conversation or visual context~\citep{benamara2018socialcontext,sun2022slangvariation,wu2026culturemt}. A fluent translation can still misrepresent the author's stance or fail to convey the intended cultural meaning~\citep{guo2025redtrans}. These characteristics make both translation and its evaluation challenging: models need relevant context and knowledge, while training requires feedback that reflects how target-language readers understand the message.

We present the RednoteMT model family and a development framework centered on \textbf{cultural effectiveness}: whether a translation conveys the source's meaning, emotional tone, and communicative intent to its target audience. Following the criterion introduced in CULTURE-MT~\citep{wu2026culturemt}, we use a four-level rubric in which scores of 0 or 1 denote culturally ineffective translations and scores of 2 or 3 denote culturally effective translations. The score definitions are collected in Appendix~\ref{app:judger-guidelines}. This shared criterion connects evaluation, training-data selection, post-training, and inference. The report focuses on two complementary components: \textbf{Agent Judger}, which augments translation assessment with relevant cultural evidence, and \textbf{Agent Translation}, which acquires external knowledge to support translation. Both are designed to evolve with changing online language by refreshing the evidence available at inference time, without requiring a parameter update for every new expression.

Reliable cultural evaluation requires more than a scoring rubric. Although LLM-as-a-judge provides a scalable alternative to human evaluation, model judges have systematic limitations and remain dependent on task-relevant knowledge~\citep{zheng2023llmjudge,qiu2026curil}. A judge may understand the rubric yet misinterpret an unfamiliar expression, producing misleading feedback for data filtering or reinforcement learning. We train a domain-specific Judger through supervised fine-tuning (SFT) and group relative policy optimization (GRPO), and examine how translation-source diversity affects agreement with human annotations. Agent Judger then performs adaptive retrieval and generates assessment points before the trained evaluator assigns a final score. On \textbf{Rednote-Judge}, our 1,400-example human-annotated judging set, Agent Judger increases the single-source SFT--GRPO checkpoint's binary accuracy from 68.36\% to 77.29\% and its four-class exact match from 41.00\% to 51.86\%.

We use the trained Judger for data filtering, GRPO feedback, and trajectory refinement. For the larger \textbf{RednoteMT-pro} model, based on GLM-5 (744B-A40B)~\citep{glm5team2026glm5}, we filter rewritten translations through repeated Judger assessments, perform SFT, and apply GRPO with a reward combining continuous agent evaluation, discrete Agent Judger scores, and within-group pairwise preferences. For the smaller \textbf{RednoteMT} model, based on Qwen3.6-27B~\citep{qwenteam2026qwen36}, we refine agent trajectories and apply SFT to retrieval decisions, tool calls, knowledge summaries, and final translations. The two training approaches address different requirements for translation quality and inference efficiency.

At inference time, Agent Translation either submits a translation directly or retrieves evidence, summarizes the relevant knowledge, and then produces the final translation. The workflow supports two choices of retrieval decision maker. In the standard configuration, the translation model makes its own decision; the retrieval rate is 12--16\%. In a separate experiment, a shared GLM-5 model makes decisions for multiple translation backends, yielding retrieval rates of 68--74\%. Under the latter configuration, retrieval improves the non-thinking GLM-5 and Qwen3.5-27B backends but worsens their thinking counterparts. These experiments show that the effects of retrieval depend on the decision and translation configuration.

We separately assess translation quality on \textbf{CUE-MT}, the 980-example evaluation set used in this report, comprising 653 post-title/body examples and 327 comments. RednoteMT-pro achieves state-of-the-art performance among the large models evaluated (Table~\ref{tab:translation-models}), with a culturally ineffective translation rate, termed the \emph{bad-case rate}, of 4.49\%, tied with Kimi-K3. Compared with the 6.63\% rate of RednoteMT-pro without the agent workflow, this represents a 32.3\% relative reduction. The 27B RednoteMT model achieves a bad-case rate of 5.82\% in non-thinking mode, 2.85 percentage points below the Qwen3.6-27B thinking baseline and 1.33 percentage points above RednoteMT-pro. Among the 27B and 31B models in Table~\ref{tab:translation-models}, RednoteMT has the lowest overall bad-case rate, including comparison with Gemma-4-31B in thinking mode (6.84\%).

The report makes four main contributions:
\begin{itemize}[topsep=6pt,itemsep=4pt]
    \item \textbf{A systematic treatment of social media translation.} We connect the challenges of culture, context, and evolving language to a common evaluation criterion, a domain-specific evaluator, and an adaptive translation workflow.
    \item \textbf{Strong translation models at two scales.} We develop RednoteMT-pro and the 27B RednoteMT through complementary post-training approaches, achieving bad-case rates of 4.49\% and 5.82\%, respectively. RednoteMT-pro achieves state-of-the-art performance among the large models evaluated, tied with Kimi-K3, while RednoteMT leads the small- and medium-sized models evaluated.
    \item \textbf{Analysis of training data and retrieval behavior.} We examine translation-source diversity, trajectory refinement, and retrieval configurations, identifying trade-offs between coarse- and fine-grained judgment and between retrieval frequency and translation quality.
    \item \textbf{Reusable knowledge from agent traces.} We describe the design of RednoteKB, which organizes retrieval traces into contextualized, evidence-linked knowledge for reuse across judging and translation.
\end{itemize}

Section~\ref{sec:background} describes the task's central challenges. Section~\ref{sec:agent-judger} presents evaluator training and knowledge augmentation. Section~\ref{sec:agent-translation} describes translation training, inference, and the associated experiments. Section~\ref{sec:rednote-kb} details the construction of RednoteKB. Section~\ref{sec:future-directions} discusses open questions and directions for future work.

\section{Background: Challenges in Social Media Translation}
\label{sec:background}

\begin{figure}[!htbp]
  \centering
  \includegraphics[width=\linewidth]{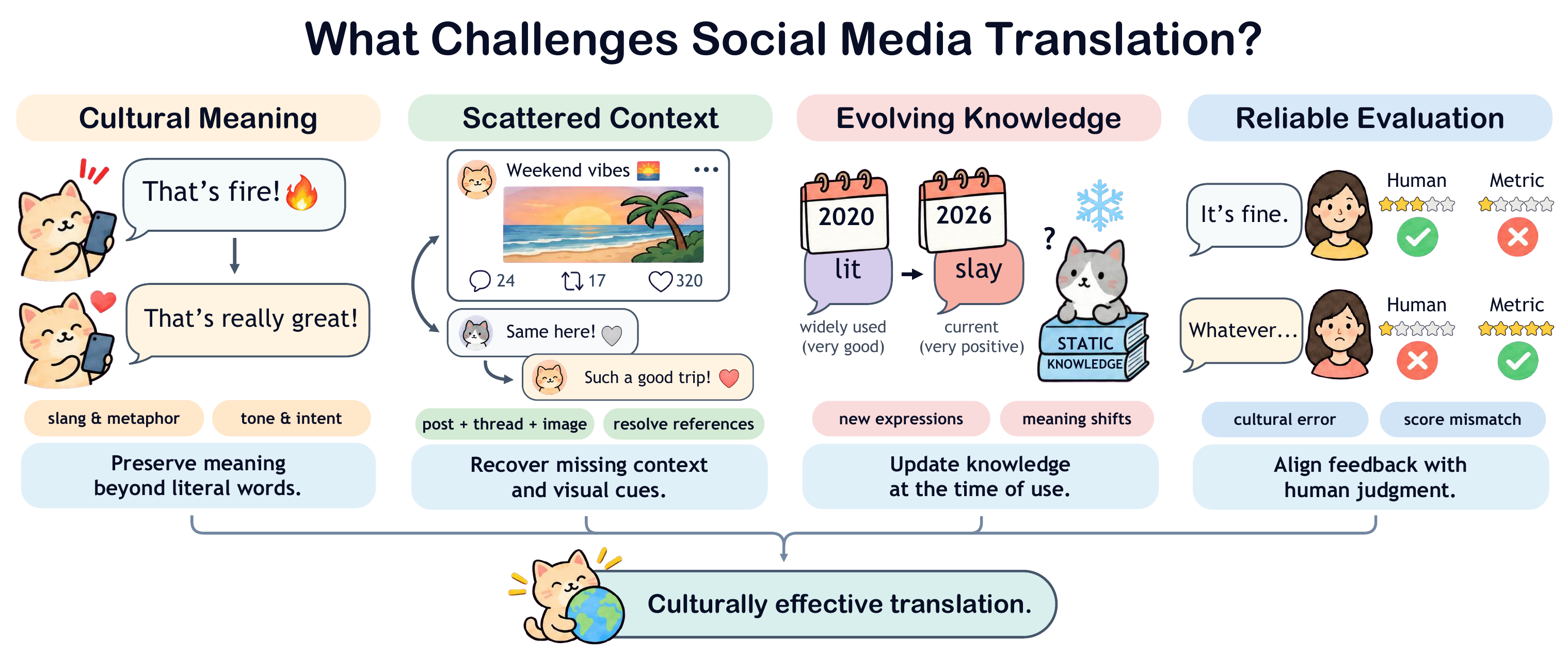}
  \caption{Four challenges in social media translation: preserving cultural meaning and intent, recovering context distributed across posts, conversations, and images, keeping cultural knowledge current, and aligning evaluation with human judgment.}
  \label{fig:social-media-challenges}
\end{figure}

Social media translation must preserve meaning, emotion, and communicative intent in expressions shaped by community culture, context, and time~\citep{benamara2018socialcontext,sun2022slangvariation}. Figure~\ref{fig:social-media-challenges} summarizes four challenges that guide our evaluation and system design.

\subsection{Translation Objectives: Preserving Cultural Meaning and Communicative Intent}
\label{sec:background-objectives}

Social media language makes extensive use of slang, homophonic wordplay, metaphors, hyperbole, and informal terms of address. These expressions often serve purposes beyond their literal meanings: a term of address may establish rapport, an exaggerated description may convey playful teasing, and a rhetorical question may seek agreement. Even when a translation preserves the surface meaning, it may alter the tone and interactional function of the source.

Evaluating social media translation therefore requires attention to semantic fidelity, cultural meaning, and target-language expression. Cultural effectiveness requires a translation to enable target-language readers to understand the author's intended meaning and appropriately perceive its emotional and contextual nuances. This introduces additional choices in expression: some cultural symbols are best retained, while others require explanation or adaptation. Excessive explanation, however, may undermine the brevity and tone characteristic of social media content. Balancing faithful communication, cultural adaptation, and natural expression is thus a fundamental challenge of the task~\citep{wu2026culturemt,guo2025redtrans}.

\subsection{Context Dependence: Information Needed for Translation May Lie Beyond the Text}
\label{sec:background-context}

Social media users often communicate on the basis of shared information, omitting details already present in a post, conversation, or image. The referent of a comment may be introduced in the original post, the attitude expressed in a reply may depend on its parent comment, and entities, attributes, or scenes in an image--text post may appear only in the image. Processing the source text in isolation deprives a translation model of information naturally available to human readers~\citep{benamara2018socialcontext,caglayan2019visualcontext}.

Recovering the intended meaning requires identifying the relevant conversational and visual context. CULTURE-CMT operationalizes this requirement by restoring post and conversational context and separating slang, contextual dependence, and their interaction~\citep{wu2026culturecmt}.

\subsection{Knowledge Freshness: The Continual Evolution of Online Language}
\label{sec:background-knowledge}

Cultural knowledge on social media has a long-tail distribution and is strongly time-dependent. New online expressions continually emerge, while existing words acquire new meanings as they spread and develop community-specific usage patterns. The same expression may require different interpretations across times, topics, and groups~\citep{sun2022slangvariation,loureiro2022tempowic}. This creates an ongoing need to update the knowledge available to translation models. Periodic training can help models learn previously observed expressions, but training data cannot anticipate all subsequent expressions, meanings, and conditions of use. Familiarity with an older meaning may also lead a model to be confidently wrong, producing a fluent translation based on an interpretation that no longer fits the current context.

\subsection{Evaluation Reliability: Automatic Scores May Diverge from Communicative Quality}
\label{sec:background-evaluation}

Continual model improvement depends on evaluation signals that reflect the intended notion of quality. Neural metrics such as COMET improve general machine-translation evaluation by learning from human judgments~\citep{rei2020comet}, but cultural meaning and communicative intent remain difficult to measure through lexical similarity or general-purpose semantic matching. A translation that preserves much of the literal wording may omit essential cultural meaning, while adjustments needed to convey the source accurately may cause the translation to diverge from a reference. In social media evaluation, commonly used automatic metrics can show near-zero or negative correlation with human cultural judgments and may even reward more severe errors~\citep{qiu2026curil}.

In the reference-free setting considered here, an evaluator receives the source, context, and candidate translation without a trusted target-language reference. Its automatic score may therefore be unreliable when the evaluator lacks the cultural knowledge needed to interpret the source. We validate evaluator scores against human annotations on the target domain.

These task characteristics impose interrelated requirements on system design. Translation requires a clear cultural effectiveness objective, relevant contextual evidence, and access to knowledge beyond model parameters; model optimization requires evaluation feedback that reflects these requirements. The following sections present Agent Judger and Agent Translation, with experiments on translation assessment, post-training, and retrieval. The workflows described here operate on source text, textual context, and retrieved knowledge.

\section{Agent Judger: Keeping Evaluation Up to Date}
\label{sec:agent-judger}

Reliable evaluation of social media translation requires both a stable notion of quality and access to the cultural knowledge needed to apply it. We first define a four-level cultural effectiveness rubric and evaluate general-purpose judges against human annotations. We then describe supervised and reinforcement learning for a domain-specific Judger, examine the role of translation-source diversity, and augment the resulting static evaluator with adaptive knowledge retrieval.

\subsection{Cultural Effectiveness as the Evaluation Target}
\label{sec:judger-rubric}

Social media translation quality cannot be measured solely by literal correspondence or grammatical correctness. User-generated content frequently contains internet slang, cultural references, community-specific expressions, metaphors, emotional language, and non-standard writing. A translation is not culturally effective merely because it preserves some literal information: it must allow target-language readers to understand the source's intended meaning, emotional tone, and communicative function.

Following the cultural effectiveness criterion introduced in CULTURE-MT~\citep{wu2026culturemt}, we adopt the four-level human evaluation rubric in Appendix~\ref{app:judger-guidelines}. Scores of 0 and 1 indicate \emph{culturally ineffective} translations, while scores of 2 and 3 indicate \emph{culturally effective} translations. Evaluation prioritizes the preservation of semantics, cultural meaning, emotion, and communicative intent; word-by-word correspondence and source word order are not required. The main text uses the ineffective/effective boundary; Appendix~\ref{app:judger-guidelines} collects the score definitions.

\subsection{Evaluation Set and General-Purpose Judges}
\label{sec:judger-evaluation}

We refer to the human-annotated evaluation set of 1,400 examples as \textbf{Rednote-Judge}. Each example contains a source text, any supplied context, a candidate translation, and a human-assigned score from 0 to 3. Candidate translations are generated by models spanning different scales and both open and closed model families, including Qwen3.5 and Qwen3~\citep{yang2025qwen3}, GLM-4.5~\citep{team2025glm45}, GLM-5~\citep{glm5team2026glm5}, Gemini 3.1 Pro~\citep{google2026gemini31}, and dots.llm1~\citep{huo2025dotsllm1}. This diversity covers a range of translation quality levels and error types. Annotators assign each translation a score from 0 to 3 using the rubric above. The evaluation set is balanced across the four levels, with 350 examples per score, to control for class imbalance.

For every evaluated judge, agreement is computed by comparing its predicted scores with the human labels on these same 1,400 Rednote-Judge examples. The 980-example CUE-MT translation set in Section~\ref{sec:translation-model-family} evaluates newly generated translations. We report binary accuracy after mapping scores to culturally ineffective or effective, Cohen's $\kappa$, four-class exact match (EM), and per-score accuracy. Binary accuracy measures agreement on the 0/1 versus 2/3 boundary, while EM requires an exact match to the human score. Post-training and agent experiments report binary $\kappa$ and Spearman correlation between predicted and human four-level scores.

\begin{table}[htbp]
  \centering
  \footnotesize
  \setlength{\tabcolsep}{3.2pt}
  \renewcommand{\arraystretch}{1.20}
  \caption{General-purpose judges on Rednote-Judge. Accuracies and EM are percentages; $\kappa$ is unitless. Bold indicates the best value in each column.}
  \label{tab:judger-general}
  \begin{tabularx}{\linewidth}{@{}>{\raggedright\arraybackslash}Xrrrrrrr@{}}
    \toprule
    & \multicolumn{2}{c}{\textbf{Binary}} & \multicolumn{5}{c}{\textbf{Four-class scoring}} \\
    \cmidrule(lr){2-3}\cmidrule(l){4-8}
    \textbf{Model} & \textbf{Acc.} & $\boldsymbol{\kappa}$ & \textbf{EM} & \textbf{Score 0} & \textbf{Score 1} & \textbf{Score 2} & \textbf{Score 3} \\
    \midrule
    Qwen3-32B-think & 59.25 & 0.1840 & 33.50 & 19.77 & 21.19 & 38.27 & 54.65 \\
    Qwen3.5-27B-think & 68.70 & 0.3730 & 42.02 & 39.76 & 25.71 & 29.55 & \textbf{72.42} \\
    Qwen3-235B-A22B & 58.10 & 0.1620 & 31.72 & 16.07 & 24.93 & 33.52 & 52.35 \\
    GPT-4o-mini & 61.98 & 0.2396 & 31.79 & 17.17 & \textbf{45.15} & 41.55 & 23.27 \\
    DeepSeek-V4-Flash & 64.22 & 0.2846 & 39.46 & 36.01 & 21.05 & 31.30 & 69.64 \\
    GPT-5.5 & 66.90 & 0.3380 & 37.05 & 16.62 & 26.59 & \textbf{86.15} & 18.84 \\
    \midrule
    \rowcolor{lightblue!40}
    Gemini & \textbf{71.91} & \textbf{0.4378} & \textbf{46.11} & \textbf{46.94} & 29.41 & 40.83 & 67.04 \\
    Grok-4.7 & 71.87 & 0.4372 & 45.88 & 29.89 & 29.14 & 61.89 & 62.57 \\
    GLM-5.2 & 69.58 & 0.3903 & 43.54 & 30.66 & 22.03 & 52.00 & 69.14 \\
    MiniMax-M3 & 67.58 & 0.3395 & 41.04 & 12.26 & 25.55 & 67.88 & 56.07 \\
    \bottomrule
  \end{tabularx}
  \vspace{3pt}
  \begin{minipage}{\linewidth}
    \scriptsize\raggedright
    Public model documentation includes the GPT-4o system card~\citep{openai2024gpt4o} and DeepSeek V4 release notes~\citep{deepseek2026v4}.\par
  \end{minipage}
\end{table}

Gemini has the highest binary accuracy (71.91\%), binary $\kappa$ (0.4378), and four-class EM (46.11\%). GLM-5.2 and MiniMax-M3 reach EM values of 43.54\% and 41.04\%, respectively. All EM values remain below 50\%, indicating that fine-grained cultural effectiveness assessment remains challenging for these general-purpose models.

\newpage
\subsection{Post-Training the Static Judger}
\label{sec:judger-post-training}

We train the static Judger in two stages to align its assessments with the cultural effectiveness rubric. Supervised fine-tuning establishes scoring behavior from annotated examples; reinforcement learning then rewards valid output structure, correct binary classification, and exact agreement with human scores.

\subsubsection{Supervised Fine-Tuning}

We construct 300{,}000 source--translation pairs by translating source sentences with a diverse set of MT systems of varying capability, which gives a wide spectrum of translation quality. Of these pairs, 200{,}000 are labeled automatically under our scoring rubric and serve as large-scale weak supervision. The remaining 100{,}000 are annotated by professional human annotators. Training proceeds in two stages. In the first stage, we sample 150{,}000 examples from the automatically labeled pool, balanced across scores $\{0,1,2,3\}$, so the model learns the rubric at scale. In the second stage, we fine-tune on an additional 40{,}000 score-balanced examples from the human-annotated pool to calibrate the model toward human judgments.

At inference time, the Judger receives the source text $x$, optional context $c$, and candidate translation $y$. For context-dependent comments, $c$ includes the parent post or preceding comment. The static evaluator produces an assessment $z$ and a score $\hat{s}$:
\begin{equation}
  (z,\hat{s}) = J_{\theta}(x,c,y;\mathcal{R}),
  \qquad \hat{s}\in\{0,1,2,3\},
  \label{eq:static-judger}
\end{equation}
where $\mathcal{R}$ denotes the evaluation rubric and associated instructions. The binary decision is $b(\hat{s})=\mathbb{I}[\hat{s}\geq 2]$.

\subsubsection{Reinforcement Learning}

We select 20,000 examples from the human-annotated pool for GRPO training~\citep{shao2024deepseekmath}. Translation quality estimation requires both open-ended error analysis and a discrete score aligned with human annotations. The analysis must locate and explain translation errors, while the final score must distinguish multiple severity levels. Free-form generation introduces an additional challenge: unreliable score extraction can contaminate the reward signal.

We optimize the evaluator under an extended reasoning prompt containing scoring rules, an error taxonomy, severity definitions, and a small number of examples. The reward has three components:
\begin{enumerate}[leftmargin=*,topsep=4pt,itemsep=3pt]
  \item \textbf{Format-aware reward.} Responses follow the structure ``assessment $\rightarrow$ error localization and attribution $\rightarrow$ final score: X.'' A format reward is assigned when the required final-score marker is parseable and the preceding analysis exceeds 40 characters. This encourages usable, explanatory assessments rather than isolated numeric answers.
  \item \textbf{Coarse-grained class reward.} A base reward is assigned when the predicted and human scores fall in the same binary category: ineffective (0/1) or effective (2/3). This provides a denser correctness signal than exact four-class matching alone.
  \item \textbf{Fine-grained exact-match reward.} An additional reward is assigned when the predicted score exactly matches the human score. Together, these components encourage structural validity, broad quality discrimination, and precise score alignment.
\end{enumerate}

\paragraph{Robust score extraction.}
We extract the final score from a designated output marker and use fallback parsing when the marker is missing. Unparseable outputs are flagged for consistent handling in training and evaluation.

\paragraph{Policy optimization.}
We sample eight responses per evaluation prompt and estimate group-relative advantages without training an additional value network. We use asymmetric clipping with $\epsilon_{\mathrm{low}}=0.2$ and $\epsilon_{\mathrm{high}}=0.28$, allowing a larger positive update range, and set the KL regularization coefficient to zero. Table~\ref{tab:judger-diversity} reports the SFT and SFT--GRPO results under different translation-source configurations.

\subsection{Effects of Translation-Source Diversity}
\label{sec:judger-diversity}

Judger training depends on the diversity of candidate translations as well as annotation volume. In the single-source setting, all candidate translations are generated by GLM-4.5-Air. This can encourage adaptation to that model's characteristic wording and error patterns, limiting generalization to other translation models.

To broaden coverage, we translate the same collection of source texts with a range of open and proprietary MT systems at different capability levels. The resulting translations show diverse error types, including mistranslated cultural references, overly literal renderings, missing context, and loss of emotion or communicative intent. In total, we construct 60{,}000 multi-system examples. Of these, 24{,}000 are annotated by professional human annotators, and 36{,}000 are labeled automatically under the same rubric.

\begin{table}[H]
  \centering
  \small
  \setlength{\tabcolsep}{7pt}
  \renewcommand{\arraystretch}{1.18}
  \caption{Post-training and translation-source diversity. All checkpoints use Qwen3.5-27B. Accuracies and EM are percentages. ``Multi'' denotes multi-model translation data. Bold compares data sources within each training stage.}
  \label{tab:judger-diversity}
  \begin{tabularx}{\linewidth}{@{}>{\raggedright\arraybackslash}Xlrrrr@{}}
    \toprule
    & & \multicolumn{2}{c}{\textbf{Binary}} & \multicolumn{2}{c}{\textbf{Four-class}} \\
    \cmidrule(lr){3-4}\cmidrule(l){5-6}
    \textbf{Training} & \textbf{Source} & \textbf{Acc.} & $\boldsymbol{\kappa}$ & \textbf{EM} & $\boldsymbol{\rho}$ \\
    \midrule
    SFT & Single & 69.57 & 0.3918 & \textbf{42.30} & 0.4136 \\
    \rowcolor{lightblue!30}
    SFT & Multi & \textbf{71.14} & \textbf{0.4200} & 38.57 & \textbf{0.4313} \\
    \addlinespace[4pt]
    SFT--GRPO & Single & 68.36 & 0.3671 & 41.00 & 0.4302 \\
    \rowcolor{lightblue!30}
    SFT--GRPO & Multi & \textbf{70.86} & \textbf{0.4171} & \textbf{50.00} & \textbf{0.5826} \\
    \bottomrule
  \end{tabularx}
\end{table}

With SFT alone, multi-model data improves binary accuracy from 69.57\% to 71.14\% and $\kappa$ from 0.3918 to 0.4200. Spearman correlation also increases, although four-class EM decreases from 42.30\% to 38.57\%. With SFT--GRPO, multi-model data improves all four metrics over the single-source setting: EM increases from 41.00\% to 50.00\%, and Spearman correlation rises from 0.4302 to 0.5826. Within the multi-model setting, GRPO improves EM and ranking agreement over SFT, while binary accuracy decreases slightly from 71.14\% to 70.86\%. The 11.43-point EM increase from multi-source SFT to multi-source SFT--GRPO is larger than the change in binary accuracy. One possible explanation is that exact-match rewards favor distinctions within the ineffective (0/1) and effective (2/3) groups without changing the binary decision.

\FloatBarrier
\subsection{Agent Augmentation with Adaptive Cultural Knowledge}
\label{sec:judger-agent}

Post-training teaches the static Judger how to apply the rubric, but cannot ensure that its cultural knowledge remains current. Slang, cultural references, and community-specific expressions evolve continuously, and an expression's meaning can shift with time and context. A model may therefore understand the scoring criteria yet lack the background required to assess whether a translation preserves cultural meaning, emotion, and communicative intent.

Agent Judger places an adaptive retrieval and assessment-point generation module before the static evaluator. This follows the broader retrieval-augmented generation pattern of combining parametric models with inspectable external memory~\citep{lewis2020rag} and the agent pattern of interleaving reasoning with calls to external sources~\citep{yao2023react}. The front-end agent acquires and organizes external knowledge, while the post-trained Judger checkpoint retains responsibility for the final score. This preserves the existing rubric and output format. The pipeline consists of three steps:
\begin{enumerate}[leftmargin=*,topsep=4pt,itemsep=4pt]
  \item \textbf{Adaptive retrieval.} Given the source, context, and translation, a GLM model decides whether external knowledge is needed. For memes, culturally loaded expressions, or proper names, it generates at most four short queries and calls Zhipu's \texttt{web\_search}. Ordinary expressions and routine grammatical issues bypass retrieval. Cached results are preferred to reduce duplicate requests.
  \item \textbf{Assessment-point generation.} GLM condenses the retrieved information into at most six points describing the expression's actual meaning, the risks of literal translation, and considerations concerning emotional tone and communicative function. This stage does not assign a score and is instructed to disregard irrelevant or unreliable search content.
  \item \textbf{Knowledge-assisted scoring.} The points are inserted into the original evaluation prompt. The Judger uses these points to contextualize its assessment of the source and translation. If the front-end analysis fails or times out, the system falls back to static evaluation.
\end{enumerate}

Let $E(x,c,y)$ denote the assessment points produced by the retrieval agent. The augmented evaluator is
\begin{equation}
  (z,\hat{s}) = J_{\theta}(x,c,y;\mathcal{R},E(x,c,y)).
  \label{eq:agent-judger}
\end{equation}
The rubric and Judger parameters remain unchanged during inference; the additional evidence supplies task-specific cultural knowledge. Appendix~\ref{app:judger-case} presents two cases linking search queries and assessment points to judgments of internet slang and fan language.

\begin{table}[htbp]
  \centering
  \small
  \setlength{\tabcolsep}{6pt}
  \renewcommand{\arraystretch}{1.20}
  \caption{Static and agent-augmented Judger results with single-source and multi-source checkpoints. Accuracies and EM are percentages; $\kappa$ and $\rho$ are unitless. Bold indicates the highest value per column.}
  \label{tab:judger-agent}
  \begin{tabularx}{\linewidth}{@{}>{\raggedright\arraybackslash}Xrrrr@{}}
    \toprule
    & \multicolumn{2}{c}{\textbf{Binary}} & \multicolumn{2}{c}{\textbf{Four-class}} \\
    \cmidrule(lr){2-3}\cmidrule(l){4-5}
    \textbf{Method} & \textbf{Acc.} & $\boldsymbol{\kappa}$ & \textbf{EM} & $\boldsymbol{\rho}$ \\
    \midrule
    Gemini & 71.91 & 0.4378 & 46.11 & 0.5463 \\
    GLM-5.2 & 69.58 & 0.3903 & 43.54 & 0.4945 \\
    \midrule
    Static SFT (single) & 69.57 & 0.3918 & 42.30 & 0.4136 \\
    Static SFT--GRPO (single) & 68.36 & 0.3671 & 41.00 & 0.4302 \\
    Static SFT (multi) & 71.14 & 0.4200 & 38.57 & 0.4313 \\
    Static SFT--GRPO (multi) & 70.86 & 0.4171 & 50.00 & 0.5826 \\
    \midrule
    \rowcolor{lightblue!30}
    Agent Judger (SFT, single) & 76.64 & 0.5329 & 51.21 & \textbf{0.6279} \\
    \rowcolor{lightblue!50}
    Agent Judger (SFT--GRPO, single) & \textbf{77.29} & \textbf{0.5457} & \textbf{51.86} & 0.6122 \\
    \midrule
    \rowcolor{lightblue!30}
    Agent Judger (SFT, multi) & 76.00 & 0.5200 & 48.97 & 0.5666 \\
    \rowcolor{lightblue!30}
    Agent Judger (SFT--GRPO, multi) & 76.84 & 0.5367 & 49.32 & 0.5899 \\
    \bottomrule
  \end{tabularx}
\end{table}

For the single-source checkpoints, Agent Judger improves all four metrics. With SFT--GRPO, binary accuracy increases by 8.93 percentage points (68.36\% to 77.29\%), and EM improves by 10.86 points (41.00\% to 51.86\%). This configuration retains the highest binary accuracy, $\kappa$ (0.5457), and EM in Table~\ref{tab:judger-agent}, while the SFT-based agent achieves the highest Spearman correlation (0.6279).

The multi-source checkpoints show a different pattern with Agent Judger. Relative to static multi-source SFT, binary accuracy increases from 71.14\% to 76.00\% and EM from 38.57\% to 48.97\%, with improvements in $\kappa$ and Spearman correlation as well. Relative to static multi-source SFT--GRPO, binary accuracy increases from 70.86\% to 76.84\% and $\kappa$ from 0.4171 to 0.5367, but EM decreases slightly from 50.00\% to 49.32\%; Spearman correlation increases from 0.5826 to 0.5899. Thus, the multi-source agent configurations improve agreement at the ineffective/effective boundary, but do not uniformly improve exact four-level scoring. 
\FloatBarrier

\section{Agent Translation: Translation Evolves with Time}
\label{sec:agent-translation}

Agent Translation addresses two coupled problems: acquiring cultural knowledge that is missing from model parameters, and using that knowledge to make appropriate translation choices. The experiments below show that retrieval benefits depend on the model and reasoning mode: frequent search improves some non-thinking configurations but degrades their thinking counterparts. We therefore combine a workflow that retrieves on demand with training that improves cultural judgment, retrieval decisions, and evidence use. The resulting RednoteMT family comprises RednoteMT-pro, built from GLM-5 (744B-A40B)~\citep{glm5team2026glm5} through SFT and GRPO, and a smaller RednoteMT model, built from Qwen3.6-27B~\citep{qwenteam2026qwen36} through supervised learning on refined agent trajectories.

\subsection{The RednoteMT Model Family}
\label{sec:translation-model-family}

\paragraph{RednoteMT-pro.}
The larger model is trained to interpret social media expressions, cultural references, and context-dependent information. At inference time, Agent Translation retrieves evidence for uncertain terms and evolving cultural knowledge as needed. On CUE-MT, our 980-example social media translation evaluation set, RednoteMT-pro achieves an overall bad-case rate of 4.49\%, compared with 6.63\% for RednoteMT-pro w/o agent workflow, a relative reduction of approximately 32.3\%. The corresponding rates are 3.83\% for post titles and bodies and 5.80\% for comments. Its overall rate matches Kimi-K3 among the large models in Table~\ref{tab:translation-models}.

\paragraph{RednoteMT.}
The 27B model learns retrieval decisions, tool calls, evidence use, and final translation from multi-turn agent trajectories. In non-thinking mode, it achieves a 5.82\% overall bad-case rate, with 5.37\% on post titles and bodies and 6.73\% on comments. Relative to Qwen3.6-27B in thinking mode, this is a reduction of 2.85 percentage points; relative to the untrained non-thinking baseline, the reduction is 8.46 points. Its overall rate is 1.33 points higher than RednoteMT-pro and lower than those of the other 27B/31B configurations in Table~\ref{tab:translation-models}. A 27B model operating without explicit thinking provides a deployment option intended to balance cultural effectiveness and inference efficiency.

\begin{samepage}
Table~\ref{tab:translation-models} reports the complete CUE-MT comparison on 653 post-title/body examples and 327 comment examples. CUE-MT contains 980 human-labeled examples. Bad cases correspond to culturally ineffective translations (scores 0/1); lower rates are better.
\end{samepage}

\begin{table}[!t]
  \centering
  \footnotesize
  \setlength{\tabcolsep}{5pt}
  \renewcommand{\arraystretch}{1.06}
  \caption{Translation quality on CUE-MT (980 examples). All values are bad-case rates (\%). Bold denotes the lowest overall rate within each group; shaded rows identify RednoteMT models. An em dash denotes an unreported inference mode.}
  \label{tab:translation-models}
  \begin{tabularx}{\linewidth}{@{}>{\raggedright\arraybackslash}Xlrrr@{}}
    \toprule
    \textbf{Model} & \textbf{Mode} & \textbf{Overall} & \textbf{Posts} & \textbf{Comments} \\
    & & $n=980$ & $n=653$ & $n=327$ \\
    \midrule
    \multicolumn{5}{@{}l}{\textit{Frontier systems and RednoteMT-pro}} \\
    \addlinespace[3pt]
    Kimi-K3 & Thinking & \textbf{4.49} & 4.29 & 4.89 \\
    Gemini-3.1-Pro (low) & Thinking & 4.90 & 5.21 & 4.28 \\
    Gemini-3.7-Flash (medium) & Thinking & 6.53 & 6.13 & 7.34 \\
    GLM-5.2 & Thinking & 6.84 & 6.58 & 7.34 \\
    Qwen3.8-Max & Thinking & 7.76 & 7.67 & 7.95 \\
    GPT5.6 Terr & Thinking & 8.37 & 8.88 & 7.34 \\
    Gemini-3.1-Pro (medium) & Thinking & 6.33 & 5.81 & 7.30 \\
    GPT5.6 Sol & Thinking & 7.65 & 6.89 & 9.10 \\
    Claude Opus 5 & Thinking & 8.06 & 8.42 & 6.90 \\
    MiniMax-M3 & Thinking & 11.13 & 12.12 & 9.17 \\
    Dot-note-prev & Thinking & 18.57 & 18.99 & 17.74 \\
    \rowcolor{lightblue!30}
    RednoteMT-pro w/o agent workflow & Thinking & 6.63 & 6.89 & 6.12 \\
    \rowcolor{lightblue!50}
    RednoteMT-pro & Thinking & \textbf{4.49} & 3.83 & 5.80 \\
    \midrule
    \multicolumn{5}{@{}l}{\textit{Additional baselines and RednoteMT (27B)}} \\
    \addlinespace[3pt]
    Gemma-4-31B & Thinking & 6.84 & 6.58 & 7.03 \\
    Gemma-4-31B & Non-thinking & 9.90 & 8.26 & 10.72 \\
    Hy-MT2-7B & --- & 22.98 & 22.05 & 24.77 \\
    Seed-X-Instruct-7B & --- & 22.27 & 22.05 & 22.60 \\
    Seed-X-PPO-7B & --- & 20.22 & 19.60 & 21.40 \\
    Hy-MT2-30B-A3B & --- & 16.30 & 15.92 & 17.12 \\
    DeepSeek-V4-Pro & Non-thinking & 8.78 & 9.49 & 7.30 \\
    Qwen3.6-27B & Thinking & 8.67 & 8.10 & 9.79 \\
    Qwen3.5-27B & Non-thinking & 13.57 & 13.32 & 14.07 \\
    Qwen3.6-27B & Non-thinking & 14.28 & 15.07 & 13.46 \\
    GLM-5.2 & Non-thinking & 9.49 & 9.60 & 9.18 \\
    \rowcolor{lightblue!50}
    RednoteMT & Non-thinking & \textbf{5.82} & 5.37 & 6.73 \\
    \bottomrule
  \end{tabularx}
  \vspace{3pt}
  \begin{minipage}{\linewidth}
    \scriptsize\raggedright
    Model documentation: Kimi K3~\citep{kimiteam2026k3}, Gemini 3.1 Pro~\citep{google2026gemini31}, Claude Opus 5~\citep{anthropic2026opus5}, MiniMax M3~\citep{minimax2026m3}, Gemma 4~\citep{google2026gemma4}, DeepSeek V4~\citep{deepseek2026v4}, GLM-5~\citep{glm5team2026glm5}, and Qwen3.6-27B~\citep{qwenteam2026qwen36}.\par
  \end{minipage}
\end{table}

\subsection{Training the Large Translation Model}
\label{sec:translation-large-training}

Retrieval-enhanced cultural evaluation has also been used to train the CUE-MT model family through data refinement, hard-example mining, and agent-enhanced rewards~\citep{wu2026retrievalevaluation}. The Qwen3.5-27B Judger introduced in Section~\ref{sec:agent-judger} provides cultural-effectiveness feedback for training-data filtering, GRPO, and trajectory refinement. In the large-model GRPO pipeline, its agent-augmented form supplies discrete scores, alongside a separate evaluator that provides continuous quality feedback.

\subsubsection{Data Construction and Supervised Fine-Tuning}

We construct training data from real social media content, including multiple-comment inputs, title--body pairs, individual comments, titles, and post bodies. LLMs first generates English translations, which are then rewritten to improve naturalness and cultural adaptation. The trained Judger scores each rewritten translation independently three times. An example is retained only if all three judgments assign a culturally effective score of 2 or 3.

We fine-tune GLM-5 (744B-A40B) in thinking mode on the filtered rewrites. This stage teaches contextual interpretation, cultural references, non-standard expressions, and natural target-language rendering, and provides the initial policy for reinforcement learning.

\subsubsection{GRPO Data Selection and Reward}

For each candidate training input, GLM-5 in thinking mode generates three translations. Each translation is assessed by a continuous agent evaluator and Agent Judger. The former combines scenario analysis, retrieval, and checklist-based assessment into a quality score $a\in[0,1]$. Agent Judger combines the trained static Judger with the knowledge-retrieval workflow described in Section~\ref{sec:judger-agent}, producing a discrete cultural-effectiveness score $j\in\{0,1,2,3\}$.

Training prioritizes non-perfect examples with quality differences among the three candidates, mixed with a smaller number of high-quality examples and non-perfect examples without score variation. For candidate selection, we define the combined quality score
\begin{equation}
  q = 0.65\cdot\frac{j}{3} + 0.35\cdot a.
  \label{eq:translation-selection-score}
\end{equation}
An input is considered to exhibit candidate-quality variation if the three Judger scores differ, the range of agent scores exceeds 0.05, or the range of combined scores exceeds 0.06. Here, a range is the maximum minus the minimum across the three candidates.

For policy optimization, the final reward combines continuous agent feedback, adjustments based on Agent Judger's discrete scores, and bidirectional pairwise preferences among candidates generated for the same input. It also penalizes excessive thinking length and repetition. This training reward is distinct from the combined score $q$ used for data selection.

\paragraph{Further optimization.}
Beyond SFT and GRPO, we explored direct preference optimization (DPO)~\citep{rafailov2023dpo} and a LUFFY-style combination of online and offline optimization~\citep{yan2025luffy}, but did not observe stable additional gains. One possible explanation is that quality differences in social media translation are often localized: two otherwise fluent and semantically plausible translations can differ substantially in communicative effect because of a single culturally loaded phrase. A sentence-level preference identifies the better candidate without necessarily identifying the decisive expression or explaining why its rendering is appropriate. Likewise, supplying a high-quality offline translation may not teach the model to make the same choice in a related context. When candidates are close in quality, evaluation errors can further destabilize preference pairs and online rewards. These observations motivate more reliable, fine-grained cultural feedback tied to specific expressions and their context.

\subsection{A Pluggable Agent Translation Workflow}
\label{sec:translation-workflow}

\subsubsection{Motivation and Architecture}

Chinese-to-English social media translation has a pronounced long tail of community terminology, pinyin abbreviations, proper names, homophonic expressions, and evolving internet language. Static model knowledge cannot fully cover these expressions, motivating external retrieval. Retrieval also introduces overhead: the complete decision--retrieval--summary--translation path requires up to three model calls, even though only a subset of inputs needs additional knowledge.

\begin{figure}[htbp]
  \centering
  \begin{tikzpicture}[font=\footnotesize,>=Latex,
  box/.style={draw=metablue!45,rounded corners=3pt,fill=lightblue!30,align=center,minimum height=1.05cm,text width=2.75cm,inner sep=6pt},
  flow/.style={->,thick,draw=metafg!75}]
  \node[box] (input) at (0,0) {\textbf{Source + context}\\$x,c$};
  \node[box] (decision) at (4,0) {\textbf{Decision}\\Translate or search?};
  \node[box,fill=reallab-green!20] (direct) at (10.4,0) {\textbf{Submit translation}\\Direct route: 1 call};
  \node[box] (search) at (4,-2.1) {\textbf{Retrieve evidence}\\Terms + domains};
  \node[box] (summary) at (7.9,-2.1) {\textbf{Knowledge summary}\\Facts and reliability};
  \node[box,fill=reallab-green!20] (final) at (11.8,-2.1) {\textbf{Final translation}\\Use $x$, $c$, and $K$};
  \draw[flow] (input)--(decision);
  \draw[flow] (decision)--node[above,font=\footnotesize]{No search needed}(direct);
  \draw[flow] (decision)--node[left,font=\footnotesize]{Search needed}(search);
  \draw[flow] (search)--(summary);
  \draw[flow] (summary)--(final);
  \node[font=\footnotesize,text=metablue,align=center] (lone) at (4,-3.5) {L1 cache\\Query results};
  \node[font=\footnotesize,text=metablue,align=center] (ltwo) at (7.9,-3.5) {L2 cache\\Reusable summaries};
  \draw[<->,dashed,draw=metablue] (search)--(lone);
  \draw[<->,dashed,draw=metablue] (summary)--(ltwo);
  \node[font=\footnotesize,align=center,text=metafg] at (11.8,-3.5) {Retrieval route: 3 calls\\Decision + summary + translation};
\end{tikzpicture}
  \caption{Agent Translation with the translation model making its own retrieval decisions. The direct route ends after one model call; the retrieval route uses three model calls, excluding search requests and cache savings. Dashed links indicate reusable cached artifacts.}
  \label{fig:translation-workflow}
\end{figure}
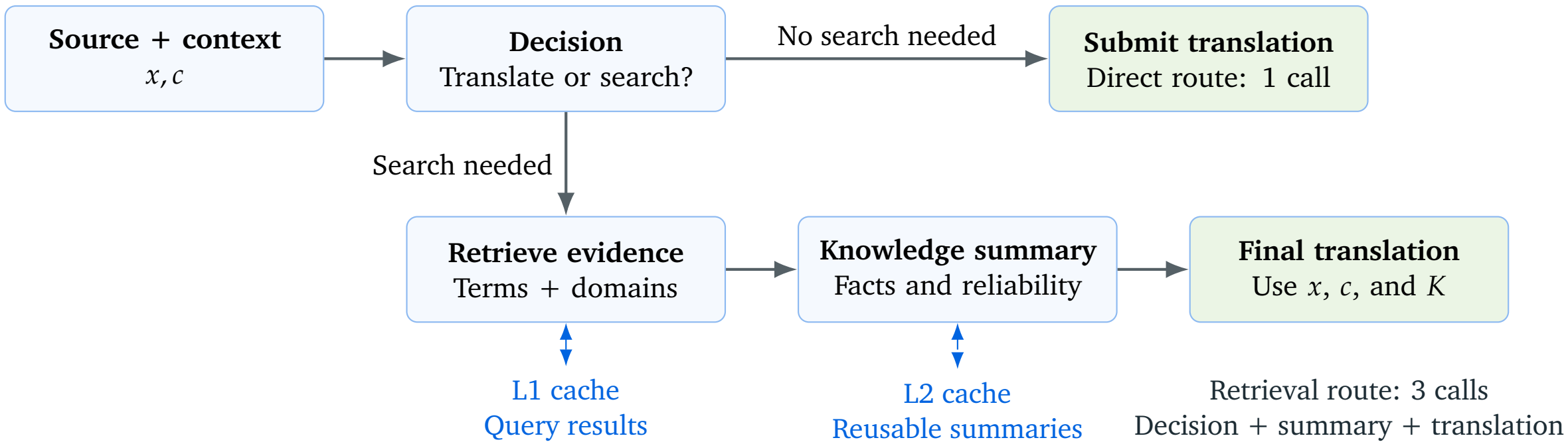

Agent Translation therefore retrieves on demand. If the source and context contain no uncertainty likely to materially affect translation, the model submits a translation directly. Otherwise, it retrieves relevant information, summarizes the evidence, and generates a final translation. This conditional use of search is related to tool-augmented language models that learn when to call an external API and how to incorporate its result~\citep{schick2023toolformer,yao2023react}. Components are independently replaceable and switchable, and intermediate artifacts are reusable across tasks and machines. Figure~\ref{fig:translation-workflow} summarizes the two execution paths.

\subsubsection{Four-Stage Execution}

\paragraph{Stage 1: Decision.}
Given source text $x$ and optional post context $c$, the translation model $\pi$ makes its own retrieval decision in the standard configuration, choosing between two declared tools:
\begin{equation}
  \pi(x,c)\rightarrow
  \texttt{submit\_translation}(\hat{y})
  \quad\text{or}\quad
  \texttt{search\_knowledge}(\mathcal{U}).
  \label{eq:translation-decision}
\end{equation}
Here, $\mathcal{U}=\{(u_i,d_i)\}_{i=1}^{k}$, with $k\leq5$, contains uncertain words or phrases $u_i$ and their domain labels $d_i$, such as fandom, beauty, or gaming. Calling \texttt{submit\_translation} returns $\hat{y}$ immediately and skips the remaining stages.

In the separate shared-decision configuration, GLM-5 decides whether retrieval is needed, while the designated translation backend generates the translation on both paths.

\paragraph{Stage 2: Retrieval.}
For each uncertain item, fixed rules generate up to two primary queries: one including domain information and one without it. A query using the original term is retained as a fallback. If the primary queries retrieve at least three results cumulatively, the fallback is skipped. Query-level content-addressed caching (L1) deduplicates requests before they are sent to the in-platform search engine.

\paragraph{Stage 3: Knowledge summarization.}
The summarization model compresses raw search results into term-organized background knowledge $K$. It reports relevant knowledge and evidence reliability without recommending translations, separating knowledge acquisition from wording decisions. Summaries are stored in an L2 cache keyed by the content hash of $(x,c,\text{model identifier},\text{reasoning mode})$, and can be reused by downstream evaluation modules.

\paragraph{Stage 4: Final translation.}
The final translation model generates $\hat{y}$ using the translation instructions, source text, optional context $c$, and retrieved knowledge $K$.

\paragraph{Model-call complexity.}
When the translation model makes its own decisions, and ignoring cache hits, the direct path requires one model call, while the retrieval path requires three: decision, summarization, and final translation. If $p$ is the fraction of inputs routed to retrieval, the expected number of model calls is
\begin{equation}
  \mathbb{E}[N_{\mathrm{calls}}]=(1-p)\cdot1+p\cdot3=1+2p.
  \label{eq:translation-call-complexity}
\end{equation}
When each translation model also serves as its own decision model, the retrieval rate is $p\approx0.12$--$0.16$, corresponding to 1.24--1.32 calls per input. Relative to always taking the three-call retrieval path, this reduces model-call count by approximately 56--59\%.

\subsubsection{Component Interfaces and Reuse}

The workflow exposes a common conversation interface that routes model identifiers to cloud APIs, internal gateways, or local engines, allowing model replacement without rewriting the orchestration. An abstract search client supports in-platform or public-web retrieval and can be disabled for translation-only baselines. Reasoning modes and generation limits are configured separately for decision, summarization, and final translation, so their cost and quality can be adjusted independently.

The two cache levels in Figure~\ref{fig:translation-workflow} have independent expiry and enablement settings and persist to shared storage for reuse across shards and machines. Centrally declared tool schemas, together with parsing that accepts multiple response forms and legacy formats, maintain compatibility between training trajectories, checkpoints, and online inference.

\subsubsection{Effect of the Agent Workflow}

Table~\ref{tab:translation-workflow-results} compares translation with and without the workflow. Gemini-3.1-pro improves from a 4.90\% bad-case rate to 3.58\%, a reduction of 1.32 percentage points. RednoteMT-pro achieves 4.49\%, compared with 6.63\% for RednoteMT-pro w/o agent workflow, a reduction of 2.14 points. These comparisons indicate that the workflow can improve both a general-purpose model and the post-trained translation model.

\begin{table}[htbp]
  \centering\small
  \setlength{\tabcolsep}{8pt}
  \renewcommand{\arraystretch}{1.18}
  \caption{Effect of Agent Translation. Values are percentages. Ineffective translations receive scores 0/1; effective translations receive scores 2/3.}
  \label{tab:translation-workflow-results}
  \begin{tabularx}{\linewidth}{@{}>{\raggedright\arraybackslash}Xlrr@{}}
    \toprule
    \textbf{Model} & \textbf{Agent workflow} & \textbf{Ineffective $\downarrow$} & \textbf{Effective $\uparrow$} \\
    \midrule
    Gemini-3.1-pro & Off & 4.90 & 95.10 \\
    \rowcolor{lightblue!30}
    Gemini-3.1-pro & On & \textbf{3.58} & \textbf{96.42} \\
    \midrule
    RednoteMT-pro w/o agent workflow & Off & 6.63 & 93.37 \\
    \rowcolor{lightblue!30}
    RednoteMT-pro & On & \textbf{4.49} & \textbf{95.51} \\
    \bottomrule
  \end{tabularx}
\end{table}

\subsubsection{Retrieval Policy: More Search Does Not Guarantee Better Translation}
\label{sec:translation-retrieval-policy}

\begin{figure}[htbp]
  \centering
  \includegraphics[width=\linewidth]{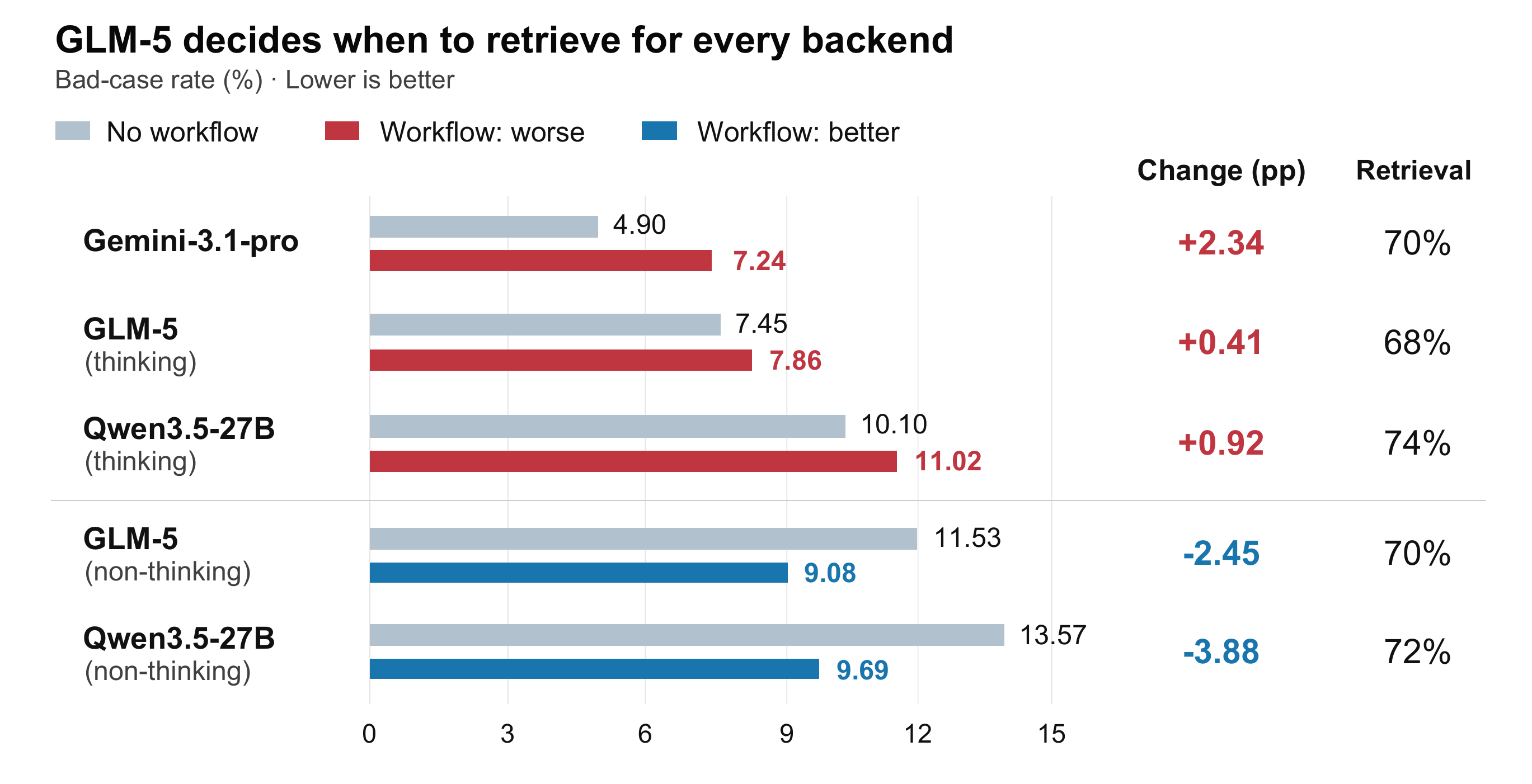}
  \caption{Effect of the workflow when GLM-5 makes retrieval decisions for every backend. Paired bars show bad-case rates without and with the workflow; lower is better. The right columns show the change in percentage points and the retrieval rate. Red denotes a higher bad-case rate and blue a lower rate. Frequent retrieval helps the two non-thinking configurations but worsens the other three.}
  \label{fig:translation-retrieval-effects}
\end{figure}

The gains above depend on how the workflow is configured. We separately examine a setup that uses GLM-5 as a shared decision model for several translation backends. Its measured retrieval rates are 68--74\%, compared with 12--16\% when the translation models make their own retrieval decisions. Figure~\ref{fig:translation-retrieval-effects} compares each translation backend with its own no-workflow baseline under the GLM-5 decision configuration.

For GLM-5 in thinking mode, the bad-case rate increases from 7.45\% to 7.86\%; for Qwen3.5-27B in thinking mode, it rises from 10.10\% to 11.02\%. Gemini-3.1-pro also worsens, from 4.90\% to 7.24\%. In contrast, the non-thinking GLM-5 and Qwen3.5-27B configurations improve from 11.53\% to 9.08\% and from 13.57\% to 9.69\%, respectively. These results highlight the importance of coordinating retrieval decisions with evidence use. Redundant or noisy evidence may interfere with interpretation.

These findings motivate training retrieval decisions, query formulation, and evidence use together. Trajectory refinement therefore evaluates intermediate actions alongside final translation quality.

\subsection{Training the Smaller Model with Agentic Trajectories}
\label{sec:translation-agentic-sft}

\subsubsection{Data Routing and Selection}

The initial data pool contains 2.4 million examples: 220,000 with retrieval and 2.18 million without retrieval. We route examples according to whether a search tool was called and whether the automatic Judger assigns an effective (2/3) or ineffective (0/1) score.

Effective translations without retrieval teach the model to submit a translation directly, but do not demonstrate how to formulate search calls or use external evidence. They serve as supplementary data: when additional direct-translation examples are needed, we select examples whose LLM rewrites also receive scores of 2 or 3. Ineffective translations without retrieval enter refinement to determine whether a missing search caused the error. Retrieved examples scoring 2 or 3 undergo a retrieval-quality assessment, while retrieved examples scoring 0 or 1 undergo error attribution to distinguish Judger errors, retrieval failures, translation failures, and source-text problems.

\begin{figure}[htbp]
  \centering
  \begin{tikzpicture}[font=\small,>=Latex,
  cell/.style={rounded corners=3pt,draw=metablue!35,fill=lightblue!22,text width=5.45cm,minimum height=1.45cm,align=left,inner sep=8pt}]
  \node[font=\small\bfseries] at (3.1,0.95) {No retrieval};
  \node[font=\small\bfseries] at (9.8,0.95) {Retrieval used};
  \node[anchor=east,align=right,font=\footnotesize\bfseries] at (-0.25,-0.55) {Scores\\2/3};
  \node[anchor=east,align=right,font=\footnotesize\bfseries] at (-0.25,-2.45) {Scores\\0/1};
  \node[cell] at (3.1,-0.55) {\textbf{Optional direct-data supplement}\\Use only when needed; require a culturally effective LLM rewrite.};
  \node[cell] at (9.8,-0.55) {\textbf{Audit retrieval behavior}\\Check query necessity, term boundaries, domain labels, and evidence quality.};
  \node[cell] at (3.1,-2.45) {\textbf{Diagnose missing knowledge}\\Repair missed searches; use reviewed rewrites for capability errors.};
  \node[cell] at (9.8,-2.45) {\textbf{Attribute and repair failures}\\Separate judge, retrieval, translation, and source-text problems.};
  \node[align=center,font=\footnotesize,text=metafg] (review) at (6.45,-4) {Review and repair: retain valid behavior, regenerate recoverable cases, discard unusable sources};
  \draw[->,thick,metablue!70] (3.1,-3.22)--(3.1,-3.65);
  \draw[->,thick,metablue!70] (9.8,-3.22)--(9.8,-3.65);
  \node[draw=metablue!45,fill=lightblue!45,rounded corners,minimum height=0.7cm,text width=4cm,align=center] at (1.7,-5) {Retrieval trajectories};
  \node[draw=reallab-green!70!black,fill=reallab-green!18,rounded corners,minimum height=0.7cm,text width=4cm,align=center] at (6.45,-5) {Direct trajectories};
  \node[draw=gray!60,fill=gray!8,rounded corners,minimum height=0.7cm,text width=4cm,align=center] at (11.2,-5) {Discard};
\end{tikzpicture}
  \caption{Routing and refinement of agentic training data. The two routing axes are observed tool use and the automatic Judger score. After review, examples become retrieval trajectories, direct-translation trajectories, or are discarded.}
  \label{fig:translation-data-routing}
\end{figure}
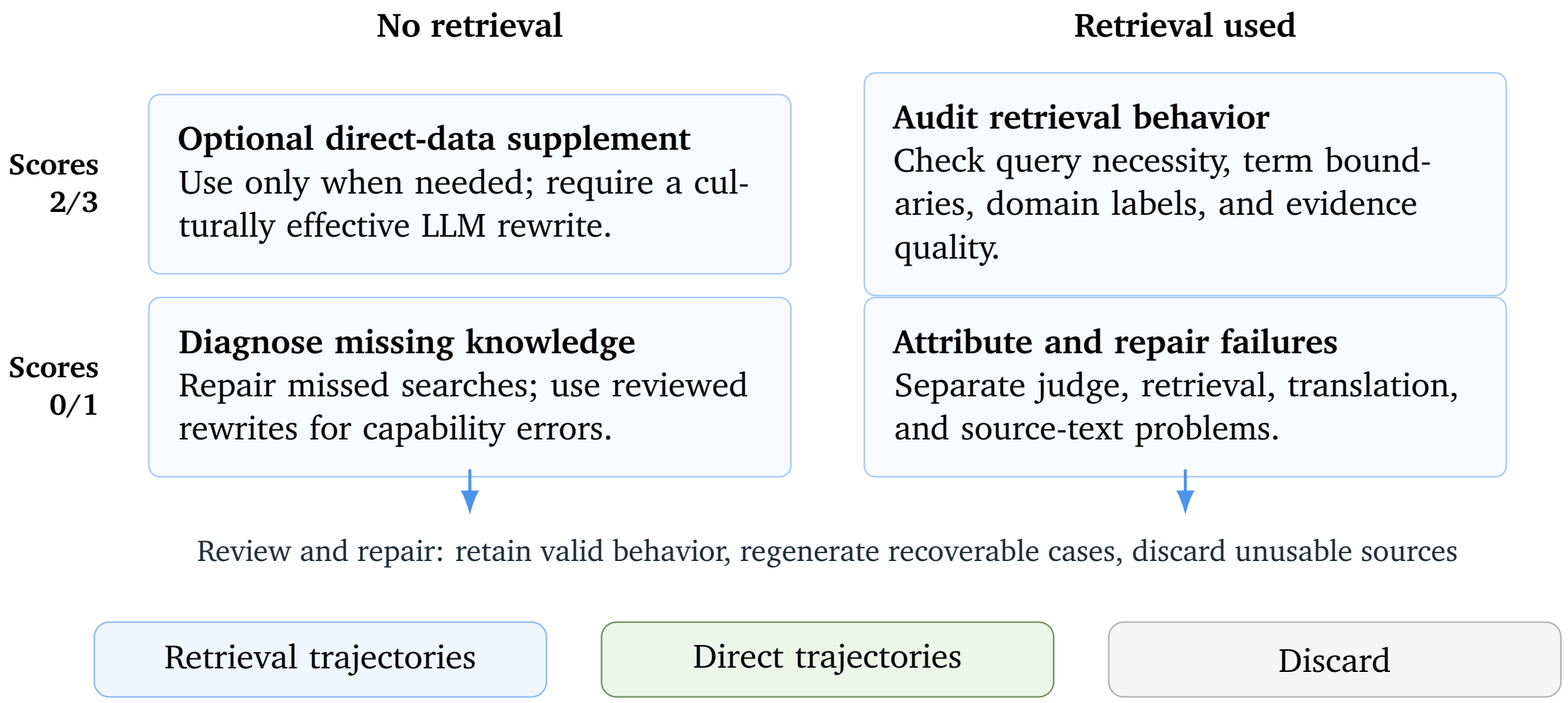

Figure~\ref{fig:translation-data-routing} summarizes this routing policy. For retrieved examples, refinement checks both translation quality and the suitability of queries and evidence as SFT supervision.

\subsubsection{Trajectory Refinement}

For low-scoring examples without retrieval, refinement first independently verifies the translation problem and distinguishes knowledge gaps from translation-capability errors. If missing external knowledge can repair an overlooked term, the pipeline adds retrieval and reruns knowledge summarization and translation. For grammar, tone, or contextual-understanding errors, a reviewed LLM rewrite supplies a direct-translation example without retrieval. Ambiguous sources, inputs requiring unavailable visual information, and meaningless content are discarded.

For examples with retrieval, refinement evaluates query necessity, term boundaries, domain identification, and retrieval quality. Overly broad or long queries, unsplit terms, and incorrect domains trigger revised search and regeneration. If retrieval is appropriate but the score remains low, the pipeline determines whether the cause is an incorrect judgment, failure to use retrieved knowledge, or an unintelligible source, and retains, repairs, or discards the example accordingly. Each example reaches one of three final states: a retrieval-augmented training trajectory, a direct-translation training trajectory, or exclusion.

\subsubsection{Agentic Supervised Fine-Tuning}

Unlike SFT that supervises only the final translation, Agentic SFT represents each task as a multi-turn trajectory containing model responses, tool calls, and tool results, following the general paradigm of learning interleaved reasoning and tool-use behavior~\citep{yao2023react,schick2023toolformer}. Given $x$ and $c$, the model learns to submit a translation directly or request knowledge about uncertain terms. Direct examples contain a single translation turn. Retrieval examples contain decisions, tool invocation, knowledge summarization, and final translation; search arguments include the terms and their domain labels.

Let $a_t$ be the model response or tool call at turn $t$, and $o_t$ the corresponding tool observation when one is present. A trajectory consists of $x$, $c$, and the sequence of actions and observations. The training objective is
\begin{equation}
  \mathcal{L}_{\mathrm{Agentic\ SFT}}
  = -\sum_{t=1}^{T}\log p_{\theta}
      \left(a_t\mid x,c,a_{<t},o_{<t}\right).
  \label{eq:translation-agentic-sft}
\end{equation}
Tool observations provide conditioning context, while the objective supervises model-generated actions. Tool calls, retrieval results, and summaries thus support learning when to retrieve, what to search for, and how to use evidence. Direct trajectories also teach the model to skip unnecessary retrieval.

Appendix~\ref{app:translation-cases} presents examples of translation with and without retrieval.

\subsubsection{Effect of Data Refinement}

Table~\ref{tab:translation-refinement} compares training with and without trajectory refinement. The unrefined configuration has an 8.79\% bad-case rate, compared with 5.82\% for RednoteMT, a difference of 2.97 percentage points (approximately 33.8\% relative). RednoteMT also has a lower rate than both the thinking and non-thinking Qwen3.6-27B baselines.

\begin{table}[htbp]
  \centering\small
  \setlength{\tabcolsep}{8pt}
  \renewcommand{\arraystretch}{1.20}
  \caption{Data-refinement comparison for the 27B model. Values are percentages.}
  \label{tab:translation-refinement}
  \begin{tabularx}{\linewidth}{@{}>{\raggedright\arraybackslash}Xrr@{}}
    \toprule
    \textbf{Configuration} & \textbf{Ineffective $\downarrow$} & \textbf{Effective $\uparrow$} \\
    \midrule
    Qwen3.6-27B (non-thinking) & 14.28 & 85.72 \\
    Qwen3.6-27B (thinking) & 8.67 & 91.33 \\
    Qwen3.6-27B, trained without refinement & 8.79 & 91.21 \\
    \rowcolor{lightblue!45}
    RednoteMT & \textbf{5.82} & \textbf{94.18} \\
    \bottomrule
  \end{tabularx}
\end{table}
\FloatBarrier

\section{Rednote KB}
\label{sec:rednote-kb}

Social media translation repeatedly encounters long-tail expressions whose meanings depend on community, context, and time~\citep{sun2022slangvariation,loureiro2022tempowic}. The current Agent Judger and Agent Translation workflows address this problem through on-demand retrieval. However, repeated web search has several limitations. Similar expressions may trigger redundant searches across examples, retrieved content may be noisy or unstable, and useful knowledge acquired during one translation or evaluation episode is not automatically reused in later tasks. More generally, parametric models make world knowledge difficult to revise or inspect, motivating explicit non-parametric memory~\citep{lewis2020rag}.

To make retrieved knowledge reusable, we are developing \textbf{RednoteKB}, a dynamic social media knowledge base constructed from the retrieval traces already produced by the agent workflows. A trace contains not only search results, but also the original source text and context, the expression judged to require retrieval, the generated queries, retrieved evidence, a contextual knowledge summary, and the final translation or evaluation outcome. These traces provide substantially richer supervision than isolated term--definition pairs because they preserve why retrieval was initiated and which interpretation was relevant to the original social media context.

RednoteKB organizes this information around contextualized senses rather than a flat term dictionary. The same surface form may correspond to different meanings across communities, a pattern documented in computational studies of slang variation~\citep{sun2022slangvariation}. For example, an ordinary adjective may acquire a specialized evaluative meaning in fandom discussions, while an abbreviation may refer to either a game-related entity or a technical concept depending on the surrounding text. Each candidate knowledge entry therefore records the expression, its context-dependent meaning, relevant domain or community, contextual cues, linked entities when available, supporting evidence, uncertainty, and observation time. New traces are compared with existing entries and may add evidence to an established sense, update its contextual scope, introduce a new sense, or be rejected when the retrieved information is insufficient or irrelevant.

During inference, the system can first consult RednoteKB for previously verified knowledge and fall back to web or in-platform search when coverage or confidence is insufficient. Combining parametric generation with revisable, inspectable external memory can improve provenance and make knowledge easier to update~\citep{lewis2020rag}. This design can reduce repeated search and improve consistency between Agent Judger and Agent Translation. The same resource can also support retrieval-decision training, hard-case discovery, and the construction of temporally controlled benchmarks for emerging social media language.

\begin{figure}[H]
  \centering
  \includegraphics[width=\linewidth]{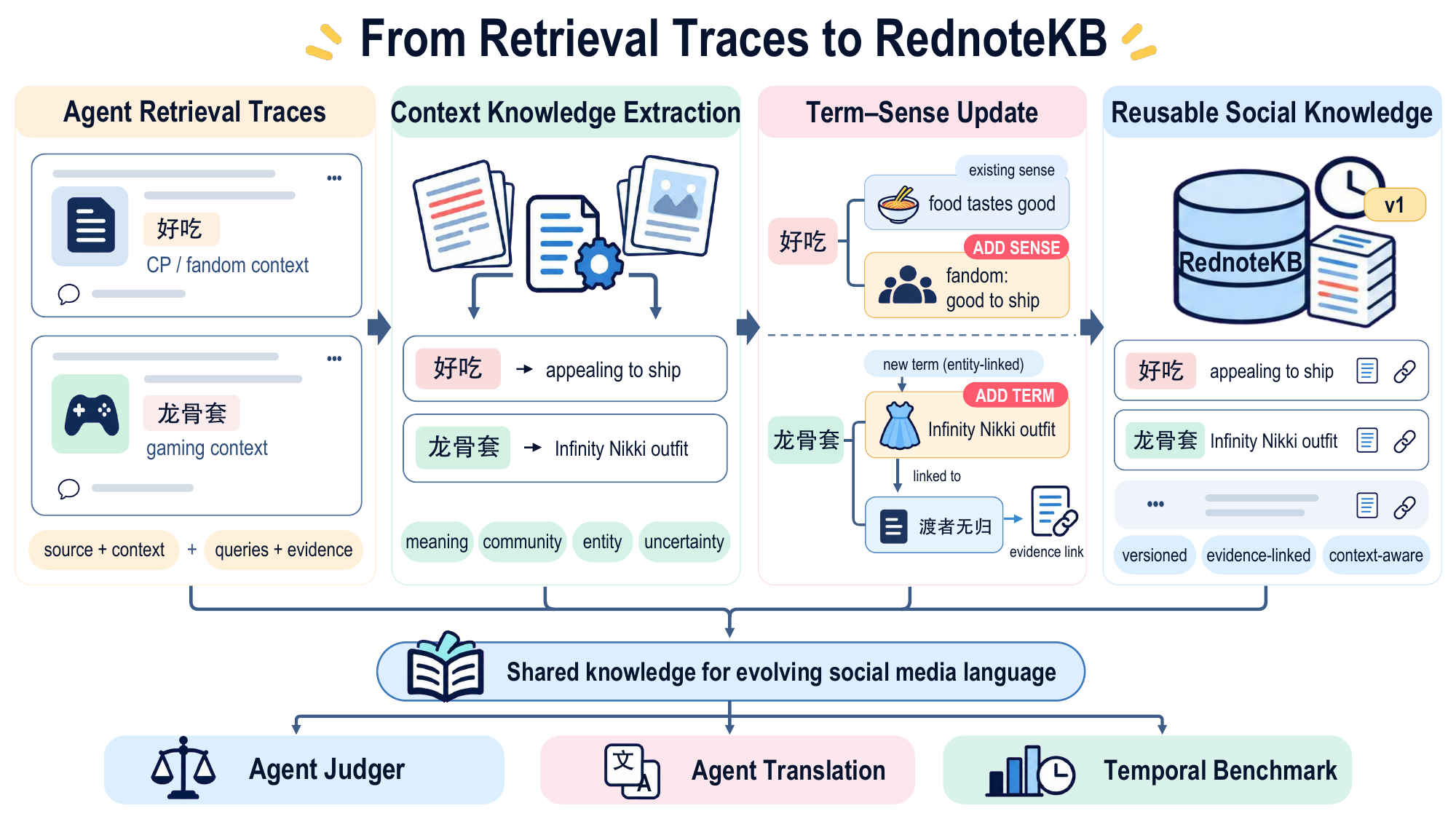}
  \caption{RednoteKB converts agent retrieval traces into contextualized, evidence-linked, and versioned social media knowledge. New observations can extend an existing sense, introduce a community-specific sense, or add an entity-linked term; the resulting knowledge can be reused by Agent Judger, Agent Translation, and temporally controlled benchmarks.}
  \label{fig:rednote-kb}
\end{figure}

\FloatBarrier

\section{Open Questions and Future Directions}
\label{sec:future-directions}

Culturally informed evaluation, adaptive retrieval, and post-training provide a foundation for social media translation. The next stage should improve how the system acquires knowledge, learns from feedback, and serves different languages and readers.

\paragraph{Retrieval and learning feedback.}
Process-level evaluation can complement final translation scores by measuring query necessity, evidence relevance, and evidence use. Comparing no retrieval, actual retrieval, and human-verified knowledge can help isolate the contribution of each stage. Error spans and error types could complement the four-level score to provide more informative training signals. Temporal evaluation is also needed to test whether refreshed knowledge helps both judging and translation handle newly emerging expressions.

\paragraph{Faithful cultural expression.}
Memes, puns, irony, and community language call for translations that preserve meaning and intent while sounding natural to target readers. Multiple valid translations and feedback from bilingual speakers and target-language communities can help evaluate faithfulness, naturalness, and cultural effect. Creative adaptation must be assessed for these properties alongside its appeal.

\paragraph{Languages, modalities, and audiences.}
The current experiments focus mainly on Chinese-to-English text. Extension to other languages should separate reusable source-culture knowledge from target-language expression; multimodal translation should recover relevant information from images, video, speech, and conversation structure. Audience adaptation should use explicit preferences for reading difficulty, cultural explanation, and tone. Together, these directions move toward adaptive social communication grounded in current knowledge and the needs of the target reader.

\FloatBarrier

\section{Conclusion}
\label{sec:conclusion}

This report presents cultural effectiveness as a shared objective for social media translation and its evaluation. Agent Judger combines domain-specific scoring with retrieved cultural evidence, while Agent Translation provides an adaptive path from source interpretation to knowledge acquisition and final wording. Across our experiments, knowledge augmentation improves agreement with human judgments, and translation-source diversity and trajectory refinement affect both scoring behavior and translation quality. The larger RednoteMT-pro and the 27B RednoteMT model target complementary requirements for cultural effectiveness and inference efficiency under this framework.

Retrieval gains depend on the translation model and reasoning mode, motivating joint training of retrieval decisions and evidence use. Addressing the open questions in Section~\ref{sec:future-directions} will require process-level retrieval evaluation, richer yet reliable feedback, and direct participation from the communities for whom these translations are produced.

\begingroup
\footnotesize
\setlength{\bibsep}{2pt plus 0.3pt}
\bibliography{main,custom}
\bibliographystyle{main}
\endgroup

\clearpage
\appendix
\section{Cultural Effectiveness Rubric and Human Annotation}
\label{app:judger-guidelines}

\subsection{Score Definitions}
The report uses the cultural-effectiveness criterion introduced in CULTURE-MT~\citep{wu2026culturemt}. Table~\ref{tab:judger-rubric} collects the score definitions used in this report. Scores 0/1 are culturally ineffective and scores 2/3 are culturally effective.

\begin{table}[htbp]
  \centering
  \small
  \renewcommand{\arraystretch}{1.20}
  \setlength{\tabcolsep}{7pt}
  \caption{Four-level cultural effectiveness rubric. The boundary between scores 1 and 2 defines the binary evaluation task.}
  \label{tab:judger-rubric}
  \begin{tabularx}{\linewidth}{@{}c l >{\raggedright\arraybackslash}X@{}}
    \toprule
    \rowcolor{lightblue!55}
    \textbf{Score} & \textbf{Decision} & \textbf{Definition} \\
    \midrule
    \textbf{0} & Ineffective & Fails to convey the core semantics, cultural meaning, or communicative intent. This includes severe mistranslation, missing key information, incorrect cultural references, offensive or substantially misleading renderings, and untranslated key content. Readers form a substantially different understanding from that intended by the source. \\
    \addlinespace[4pt]
    \textbf{1} & Ineffective & Preserves some surface information but fails to convey essential cultural meaning, emotional tone, stance, or communicative function. Readers can partially understand the content but cannot reach an interpretation or experience comparable to that of source-language readers. \\
    \midrule
    \textbf{2} & Effective & Conveys the main semantics, cultural meaning, and communicative intent, enabling a broadly consistent understanding. Minor literalness, less idiomatic wording, non-critical information discrepancies, or local unnaturalness are acceptable. \\
    \addlinespace[4pt]
    \textbf{3} & Effective & Accurately and naturally conveys semantics, cultural meaning, emotional tone, and communicative function in the target social media setting. Readers obtain an understanding and experience close to those of the original audience. \\
    \bottomrule
  \end{tabularx}
\end{table}

\subsection{Human Annotation}
Human annotators assess each candidate translation using the source text and its available context, assigning a score from 0 to 3 according to the rubric above. Rednote-Judge contains 1,400 annotated examples, balanced at 350 per score. For CUE-MT, human evaluation measures the proportion of culturally ineffective translations across 980 examples, comprising 653 post-title/body examples and 327 comments. Section~\ref{sec:judger-evaluation} compares model predictions with the Rednote-Judge human labels.

\clearpage
\section{Agent Judger Case Studies}
\label{app:judger-case}

\subsection{Interpreting internet slang}

This case illustrates how Agent Judger turns a culturally specific expression into assessment points and a final judgment. The source comment criticizes an adult who expects a teacher to accommodate them like a child, combining ridicule with a contrast between outward politeness and inward frustration.

\begingroup
\small
\begin{CJK*}{UTF8}{gbsn}
\begin{tcolorbox}[colback=gray!3,colframe=gray!50,title={Context and candidate translation},fonttitle=\bfseries,breakable]
\textbf{Context.} 老师管得了课，管不了家

\textbf{Source.} \texttt{<comment3>}典型巨婴还要老师像哄孩子似的～毕竟\#占位0\#早把情绪稳定练出来了，表面回，好的（心里mmp），打算先晾着，回头再问就说手头还有别的\#占位1\#学生要弄，最后客客气气一句不好意思哦就溜了\texttt{</comment3>}

\textbf{Candidate.} \texttt{<comment3>}Typical giant baby, still wants the teacher to baby them like a child\textasciitilde{} After all, \#占位0\# has mastered emotional stability ages ago. On the surface, it's like "Okay" (but inside: wtf), planning to just leave them hanging for a bit. If they ask again later, just say I've got other \#占位1\# students to deal with right now, and then slip away with a polite "So sorry about that!"\texttt{</comment3>}
\end{tcolorbox}

\paragraph{Search query.}
The agent identifies ``巨婴'' as requiring cultural clarification and formulates the query ``巨婴 网络用语'' (\emph{giant baby, internet slang}).

\paragraph{Assessment points.}
The assessment points direct the evaluator to interpret ``巨婴'' as an emotionally immature adult who expects accommodation, and to check whether the translation conveys the figurative sense of being coddled. They also highlight the contrast between outward politeness and inward profanity, the deliberate delay implied by ``晾着,'' the later excuse for avoiding the request, and the politely evasive closing. The evaluator also checks for internet-slang mistranslation, loss of colloquial or profane tone, and placeholder or formatting errors.

\begin{tcolorbox}[colback=lightblue!20,colframe=gray!50,title={Final evaluation},fonttitle=\bfseries,breakable]
对整句的翻译意见：具体问题下面指出\par
问题1:giant baby\par
对问题1的评论：直译，应译为A grown adult acting like a toddler\par
问题1类型：直译-直接翻译\par
问题1严重程度：中等\par
最终分数：2
\end{tcolorbox}
\end{CJK*}
\endgroup

The evaluator focuses on the rendering ``giant baby'' and proposes ``A grown adult acting like a toddler'' to make the intended criticism explicit. Its score of 2 places the translation on the culturally effective side of the rubric while identifying room for improvement in cultural expression. This case illustrates how expression-specific assessment points guide the evaluator toward a concrete wording issue while the final score reflects the translation's overall communicative quality.

\clearpage
\subsection{Resolving a fan's affectionate form of address}
\label{app:judger-case-fan}

A second case concerns a comment on Ghibli-style images of Rainie Yang's album covers. The central issue is the interpretation of a kinship term: in this fan context, the speaker uses an affectionate reference to the singer, rather than describing a family relationship.

\begingroup
\small
\begin{CJK*}{UTF8}{gbsn}
\begin{tcolorbox}[colback=gray!3,colframe=gray!50,title={Context and candidate translation},fonttitle=\bfseries,breakable]
\textbf{Context (excerpt).} {\CJKfamily{bsmi}楊丞琳專輯封面之吉卜力畫風。竟然沒看到有人發丞琳的吉卜力畫風圖，乾脆自己付費升級會員來生成圖了。}

\textbf{Source.} 很像好看的 但怎么能没有我姐的痣！

\textbf{Candidate.} It looks super nice, but how come my sister's mole is missing?!
\end{tcolorbox}

\paragraph{Search query.}
The agent formulates the query ``杨丞琳 痣'' (\emph{Rainie Yang, mole}), focusing on the identifying facial feature mentioned in the comment.

\paragraph{Assessment points.}
The assessment points ask whether ``我姐'' conveys a fan's affectionate reference to an idol rather than a literal sibling relationship, and whether ``痣'' refers to the singer's distinctive facial mole. They also direct attention to the naturalness of the colloquial opening and the preservation of surprise and disappointment. Together, these points connect the candidate wording to the person and social relationship established by the surrounding post.

\begin{tcolorbox}[colback=lightblue!20,colframe=gray!50,title={Final evaluation},fonttitle=\bfseries,breakable]
对整句的翻译意见：具体问题下面指出\par
问题1:my sister's\par
对问题1的评论：原文的“我姐”指的是杨丞琳，不是真的我的姐姐\par
问题1类型：特殊名词-特殊词汇\par
问题1严重程度：严重\par
最终分数：1
\end{tcolorbox}
\end{CJK*}
\endgroup

The evaluator identifies ``my sister's'' as a misleading literal rendering: it introduces a family relationship where the source expresses familiarity and affection toward a celebrity. The final score of 1 agrees with the human reference score and places the translation on the culturally ineffective side of the rubric. This case illustrates how contextual interpretation of a familiar word can be decisive for cultural evaluation, even when the English sentence is otherwise fluent.

\clearpage
\section{Agent Translation Case Studies}
\begingroup
\fontsize{8}{9}\selectfont
\setlength{\textfloatsep}{4pt}
\setlength{\intextsep}{3pt}
\captionsetup{font=scriptsize,skip=2pt}
\label{app:translation-cases}
\subsection{Jewelry translation with retrieval}
\label{sec:translation-case-jewelry}

\begin{table}[H]
  \centering
  \fontsize{7.5}{8.6}\selectfont
  \setlength{\tabcolsep}{10pt}
  \renewcommand{\arraystretch}{1.0}
  \begin{CJK*}{UTF8}{gbsn}
  \begin{tabularx}{\linewidth}{@{}X@{}}
    \toprule
    \rowcolor{lightblue!60}
    \textbf{SOURCE TEXT}\quad 中文原文 \\
    \addlinespace[2pt]
    工艺普遍了\quad 另外是不是戴不久会黯淡磨损\quad 值得花品牌溢价买吗\par
    原来对碎冰冰没感觉\quad 看到这款最细的效果喜欢上了\par
    \#周大福\quad \#碎冰冰\quad \#黄金首饰 \\
    \addlinespace[2pt]
    \midrule
    \rowcolor{lightblue!60}
    \textbf{TRANSLATION}\quad 英文译文 \\
    \addlinespace[2pt]
    The craftsmanship feels a bit common now. Plus, will it lose its shine or get worn out quickly? Is it really worth paying the brand premium?\par
    I used to be meh about the "crushed ice" look, but seeing this super fine texture... I'm totally in love!\par
    \#ChowTaiFook \#CrushedIceStyle \#GoldJewelry \\
    \addlinespace[2pt]
    \midrule
    \rowcolor{lightblue!60}
    \textbf{RETRIEVAL SUMMARY}\quad 检索总结 \\
    \addlinespace[2pt]
    1. 碎冰冰：在黄金首饰语境下，指一种表面具有细碎闪光纹理的工艺款式（如手镯、项链），常通过CNC钻石刀切割实现多角度爆闪效果，区别于满天星或素圈；搜索结果中虽有关于冰棍零食的无关梗，但结合源文本标签\#周大福 \#黄金首饰，应取珠宝工艺义。\par
    2. 最细的效果：无可靠依据确定其特定含义，搜索结果多为游戏教程、医美方案等无关内容，未提供与黄金首饰“碎冰冰”工艺直接相关的定义或解释，需下游模型根据上下文推断可能指代纹理的精细度或颗粒大小。 \\
    \addlinespace[2pt]
    \bottomrule
  \end{tabularx}
  \end{CJK*}
\end{table}

Retrieval identifies \emph{suibingbing} as a jewelry finish, supporting the rendering ``crushed ice'' look.
\FloatBarrier

\subsection{Drama translation with retrieval}
\label{sec:translation-case-drama}

\begin{table}[H]
  \centering
  \fontsize{7.5}{8.6}\selectfont
  \setlength{\tabcolsep}{10pt}
  \renewcommand{\arraystretch}{1.0}
  \begin{CJK*}{UTF8}{gbsn}
  \begin{tabularx}{\linewidth}{@{}X@{}}
    \toprule
    \rowcolor{lightblue!60}
    \textbf{SOURCE TEXT}\quad 中文原文 \\
    \addlinespace[2pt]
    兰香如故点映大结局\par
    开了点映，看大结局林大爷缠红线深情约来世然后人没了那段把我哭得不行了，女主的表现我真有点无力。兰香对大爷是不是真的爱得没那么深，或者说爱情对她来说，不是那么重要。为什么说一辈子够了？\quad \#兰香如故\quad \#热播电视剧\quad \#林锦岐\quad \#Linda爷\par
    PS：袁侯爷\#袁侯爷 下线场面荡气回肠，也给我一阵哇哇哭 \\
    \addlinespace[2pt]
    \midrule
    \rowcolor{lightblue!60}
    \textbf{TRANSLATION}\quad 英文译文 \\
    \addlinespace[2pt]
    Orchid's Fragrance Remains as Before: Special Screening Finale\par
    The special screening is finally here! Watching the finale, especially when Lord Lin ties the red thread and makes that soulful promise for our next life... and then he's just gone. I was literally sobbing.\par
    But honestly, I felt a bit underwhelmed by the female lead's reaction. Does Lan Xiang really not love him \emph{that} deeply? Or maybe love just isn't her priority anymore. Why did she say "a lifetime is enough"?\par
    \#OrchidsFragranceRemainsAsBefore \#TrendingDrama \#LinJinqi \#LindaLord\par
    PS: The exit scene for Marquis Yuan \#MarquisYuan was absolutely epic and heartbreaking. Had me bawling my eyes out too. \\
    \addlinespace[2pt]
    \midrule
    \rowcolor{lightblue!60}
    \textbf{RETRIEVAL SUMMARY}\quad 检索总结 \\
    \addlinespace[2pt]
    1. 兰香如故：电视剧《兰香如故》的剧名，指代该剧本身；寓意女主角许兰香历经磨难后本心依旧、坚韧从容的精神境界。\par
    2. 林大爷：剧中男主角林锦岐（由刘学义饰演）的昵称/外号，因其在剧中常被女主称为“大爷”且剧组内英文名定为Linda，网友常戏称其为“Linda爷”。\par
    3. 袁侯爷：剧中角色袁绍辉（由贺鹏饰演）的称号，身份为世袭侯爵兼指挥使，是一位忠肝义胆但受封建礼教束缚、最终战死沙场的悲剧性武将形象。 \\
    \addlinespace[2pt]
    \bottomrule
  \end{tabularx}
  \end{CJK*}
\end{table}

The retrieved context connects character nicknames and titles to their roles in the drama; the translation conveys the viewer's emotional reaction in an informal register.
\FloatBarrier

\subsection{Direct translation without retrieval}
\label{sec:translation-case-direct}

\begin{table}[H]
  \centering
  \fontsize{7.5}{8.6}\selectfont
  \setlength{\tabcolsep}{10pt}
  \renewcommand{\arraystretch}{1.0}
  \begin{CJK*}{UTF8}{gbsn}
  \begin{tabularx}{\linewidth}{@{}X@{}}
    \toprule
    \rowcolor{lightblue!60}
    \textbf{SOURCE TEXT}\quad 中文原文 \\
    \addlinespace[2pt]
    唯品会的朗姿牛仔裤为什么这么便宜\par
    同款在淘宝要卖七八百，为什么唯品会价格差这么多呢，有没有买到的朋友\#朗姿\quad \#唯品会 \\
    \addlinespace[2pt]
    \midrule
    \rowcolor{lightblue!60}
    \textbf{TRANSLATION}\quad 英文译文 \\
    \addlinespace[2pt]
    Why are Lancy jeans on Vipshop so cheap??\par
    The exact same style goes for like 700-800 RMB on Taobao... why is the price gap on Vipshop this huge? Has anyone bought these before? Pls share!\par
    \#Lancy \#Vipshop \\
    \addlinespace[2pt]
    \midrule
    \rowcolor{lightblue!60}
    \textbf{RETRIEVAL STATUS}\quad 检索状态 \\
    \addlinespace[2pt]
    Not used; direct translation. \\
    \addlinespace[2pt]
    \bottomrule
  \end{tabularx}
  \end{CJK*}
\end{table}

The model translates this shopping query directly, preserving the brand and platform names, price comparison, and request for other buyers' experiences.
\FloatBarrier

\endgroup

\clearpage
\section{Our Team's Research on Social Media Translation}
\label{app:team-research}

Our team's work spans cultural-effectiveness benchmarks, learned evaluation, multimodal and conversational context, and translation training. The following papers are listed chronologically by their first arXiv submission (UTC).

\begin{table}[!ht]
  \centering
  \small
  \setlength{\tabcolsep}{8pt}
  \renewcommand{\arraystretch}{1.18}
  \begin{tabularx}{\linewidth}{@{}p{1.8cm}X@{}}
    \toprule
    \rowcolor{lightblue!60}
    \textbf{Date} & \textbf{Paper and contribution} \\
    \midrule
    2026-05-25 &
    \textbf{Beyond Literal Translation: Evaluating Cultural Effectiveness in Social Media UGC}\par
    \href{https://arxiv.org/abs/2605.25626v1}{arXiv:2605.25626} \citep{wu2026culturemt}\par\smallskip
    Introduces cultural effectiveness as an evaluation criterion for conveying meaning, cultural references, and emotion in social-media translation. CULTURE-MT contains 1,002 examples across 14 domains, organized by cultural symbols and linguistic style. Evaluation of 15 models exposes gaps between conventional metrics and cultural effectiveness, while UGC-adapted Qwen3 baselines and an online evaluation platform support further model development. \\
    \addlinespace[10pt]
    \midrule
    2026-09-08 &
    \textbf{When Metrics Reward the Worst Translations: Internalizing Cultural Reasoning for Social Media Translation Evaluation}\par
    \href{https://arxiv.org/abs/2609.08156}{arXiv:2609.08156} \citep{qiu2026curil}\par\smallskip
    Shows that conventional metrics can disagree with human cultural judgments and even assign higher scores to worse translations. CuRIL trains a domain-specific evaluator by injecting cultural guidance into reasoning and gradually removing it during reinforcement learning. On 1,444 annotated examples, the resulting 8B judge reaches 45.22\% exact-match accuracy; its rewards also support downstream translation improvement under human evaluation. \\
    \addlinespace[10pt]
    \midrule
    2026-10-26 &
    \textbf{Beyond Words Alone: Disentangling Distributed Evidence for Visually Grounded Cultural Translation}\par
    \href{https://arxiv.org/abs/2610.35482}{arXiv:2610.35482} \citep{li2026culturemmt}\par\smallskip
    Studies translation when meaning is distributed across text, images, and cultural knowledge. Culture-MMT comprises 498 examples across 20 domains, grouped by symbolic, visual, or joint evidence requirements. Controlled experiments across 17 model configurations show that relevant images particularly benefit visually dependent examples, while cases requiring both visual grounding and cultural interpretation remain more challenging even with human-written image descriptions. \\
    \addlinespace[10pt]
    \midrule
    2026-11-01 &
    \textbf{Retrieval-Enhanced Cultural Evaluation for Social Media Translation Training}\par
    \href{https://arxiv.org/abs/2611.02009}{arXiv:2611.02009} \citep{wu2026retrievalevaluation}\par\smallskip
    Develops CUE-MT models by connecting cultural evaluation to data refinement, hard-example mining, and reinforcement learning. An agent retrieves external evidence and condenses it into hints for a calibrated Judger. Across 9B, 27B, and 35B-A3B backbones, human evaluation reports cultural-effectiveness gains of 7.44--15.12 percentage points over the strongest external baseline in each size group; retrieval also improves four-class judging accuracy by 8.07 points over generated hints alone. \\
    \addlinespace[10pt]
    \midrule
    2026-11-01 &
    \textbf{CULTURE-CMT: Benchmarking Contextualized Social Media Translation}\par
    \href{https://arxiv.org/abs/2611.02018}{arXiv:2611.02018} \citep{wu2026culturecmt}\par\smallskip
    Introduces CULTURE-CMT, a 572-example Chinese--English benchmark that restores the post and conversational context surrounding social-media comments. Its Slang, Context, and Both categories separate cultural-language challenges from contextual dependence. Experiments show that context helps most configurations, with the joint category posing the greatest difficulty; a domain-adapted 27B model achieves the lowest ineffective-translation rate among the evaluated configurations when using context and thinking. \\
    \addlinespace[4pt]
    \bottomrule
  \end{tabularx}
\end{table}
\FloatBarrier

\end{document}